\documentclass{article}
\usepackage{jfrExamplee}
\usepackage{graphicx}
\usepackage{apalike}
\usepackage{setspace}

\usepackage{moreverb,url}
\usepackage[table,xcdraw]{xcolor}
\usepackage{amsmath}
\usepackage{amssymb}
\usepackage{booktabs}
\usepackage{multirow}
\usepackage{color}
\usepackage{adjustbox}
\usepackage{xcolor}
\usepackage{algorithm}
\usepackage[vlined, ruled, algo2e]{algorithm2e}
\usepackage{caption}
\usepackage{subcaption}
\usepackage{csquotes}
\usepackage{dblfloatfix}   
\usepackage{float}
\usepackage[flushleft]{threeparttable}

\usepackage{hyperref}
\usepackage{varwidth}
\usepackage{fancyhdr}
\fancypagestyle{plain}{}
\ifodd 1

\else
\fi

\title{DCTM-RRT: Distributed and Communication-Aware Temporal Memory-Based RRT Exploration for Multi-AGV in Unknown Environments}

\author{
Billy~Pik~Lik~Lau \\ 
Temasek Laboratories,\\
National University of Singapore,\\
5A Engineering Dr 1, Singapore 117411. \\
\texttt{tl\_billylau@nus.edu.sg} \\
\And
Khattiya~Pongsirijinda \\
School of Electrical and Electronics Engineering,\\
Nanyang Technological University,\\
50 Nanyang Avenue, Singapore 639798. \\
\texttt{khattiya.p@ntu.edu.sg} \\
\AND
Zhiqiang~Cao \\
Engineering Product Development \\
Singapore University of Technology and Design \\
8 Somapah Road, Singapore 487372\\
\texttt{zhiqiang\_cao@mymail.sutd.edu.sg} \\
\And
Ran~Liu \\
School of Electrical and Electronics Engineering,\\
Nanyang Technological University,\\
50 Nanyang Avenue, Singapore 639798. \\
\texttt{ran.liu@ntu.edu.sg} \\
\AND
Chau~Yuen\thanks{Corresponding author}\\
School of Electrical and Electronics Engineering,\\
Nanyang Technological University,\\
50 Nanyang Avenue, Singapore 639798. \\
\texttt{chau.yuen@ntu.edu.sg} \\
\And
U-Xuan~Tan \\
Engineering Product Development \\
Singapore University of Technology and Design \\
8 Somapah Road, Singapore 487372\\
\texttt{uxuan\_tan@sutd.edu.sg} \\
}

\begin{document}

\maketitle
\thispagestyle{fancy}

\begin{abstract}
With the increasing need for multi-robots to explore unknown regions, the integration of efficient collaborative exploration strategies is absolutely essential.
One method to address this issue is frontier-based rapidly-exploring random tree (RRT), which has been widely deployed in autonomous ground vehicles (AGVs). 
However, its greedy tendency to select the highest reward often results in suboptimal exploration.
Additionally, it is heavily dependent on a fully connected and centralized system, which lacks robustness in exploring communication-restricted environments.
To resolve the aforementioned challenges, we propose a \underline{d}istributed and \underline{c}ommunication-aware \underline{t}emporal \underline{m}emory-based and \underline{r}apidly-exploring \underline{r}andom \underline{t}ree (DCTM-RRT) exploration strategy for distributed multi-robots in an unknown environment.
DCTM-RRT is composed of several components to promote distributed architecture, such as frontier partition, relative pose transformation, and stuck recovery functions.
Leveraging the relative pose transformation as the fundamental of exchanging information, each AGV can perform frontier partition to determine optimal unknown zone to explore, reducing overlapping between AGVs.
Moreover, the stuck recovery mechanism allows an AGV to continue its exploration even when there are no remaining frontiers in its assigned area, while other AGVs carry on with their exploration.
DCTM-RRT has exhibited a significant improvement in exploration time, ranging from 137.19\% to 209.61\% in both simulated and real-world scenarios (206.62\%) when compared to existing exploration techniques. Concurrently, it has demonstrated reduced network usage in data transmission, achieving between 19.12$\times$ and 24.93$\times$ less data transmission during the same exploration period.
The source code for our proposed work is available at \href{https://github.com/hikashi/DCTM-RRT/}{https://github.com/hikashi/DCTM-RRT/}.
\end{abstract}

\section{Introduction}
\label{sec:Introduction}

Multi-robots exploration in unknown environments has been studied by various researchers over the past few decades. 
Its application has extended to various real-life scenarios, such as exploring tunnels, unexplored caves, urban buildings, open environments, and search and rescue in collapsed buildings. 
Through exploring these unknown environments, humans can understand and perform any actionable task, which can relieve human labor from potentially dangerous tasks. 
To date, several types of exploration strategies have been proposed in the literature, such as cost-based~\cite{Basilico2011Exploration}, sensor-based~\cite{Franchi2009Sensor}, sampling-based~\cite{Umari2017Autonomous,Wang2020Sampling,Lau2022Multi}, potential field-based~\cite{Yu2021Smmr,Warren1990Multiple,pongsirijinda2024distributed}, reinforcement learning-based~\cite{Chaplot2020Learning,fernando2024scalable,Yu2022surprising,chiun2025marvel,wang2025drl}, harmonic-based~\cite{blounas2024multi} and hierarchical-based~\cite{Bartolomei2020Multi}.
These exploration strategies mostly depend on the system architecture, which can impact the computation or communication between neighboring autonomous ground vehicles (AGVs).

Currently, there are three generic types of architectures that exist in the literature: (1) centralized~\cite{Umari2017Autonomous,Lau2022Multi,gul2024adaptive}, (2) hybrid~\cite{mohamed2019hybrid,Albina2019Hybrid,ning2024hms}, and (3) distributed~\cite{Sheng2006Distributed,athukorala2025multi,Yu2021Smmr,pongsirijinda2025mef,cao2023representation}. 
In this paper, we focused on the distributed architecture, as it does not require a central decision-maker and therefore promotes the autonomy of individual AGVs.
However, constant communication between AGVs in a distributed exploration strategy is often required to ensure optimal efficiency.
For example, in a map-sharing-oriented strategy, each AGV would have to contribute a local map in order to generate a global map, resulting in a need for good communication platform for optimal performance. 
The challenge here is to make sure each AGV in the network has a certain degree of information sharing and communication-constraint based exploration has limited literature out there.
Next, related work on the distributed architecture for exploration strategies will be further discussed.

\begin{figure}[h]
	\centering
	\vspace{-0.1cm}
	\includegraphics[width=0.88\textwidth]{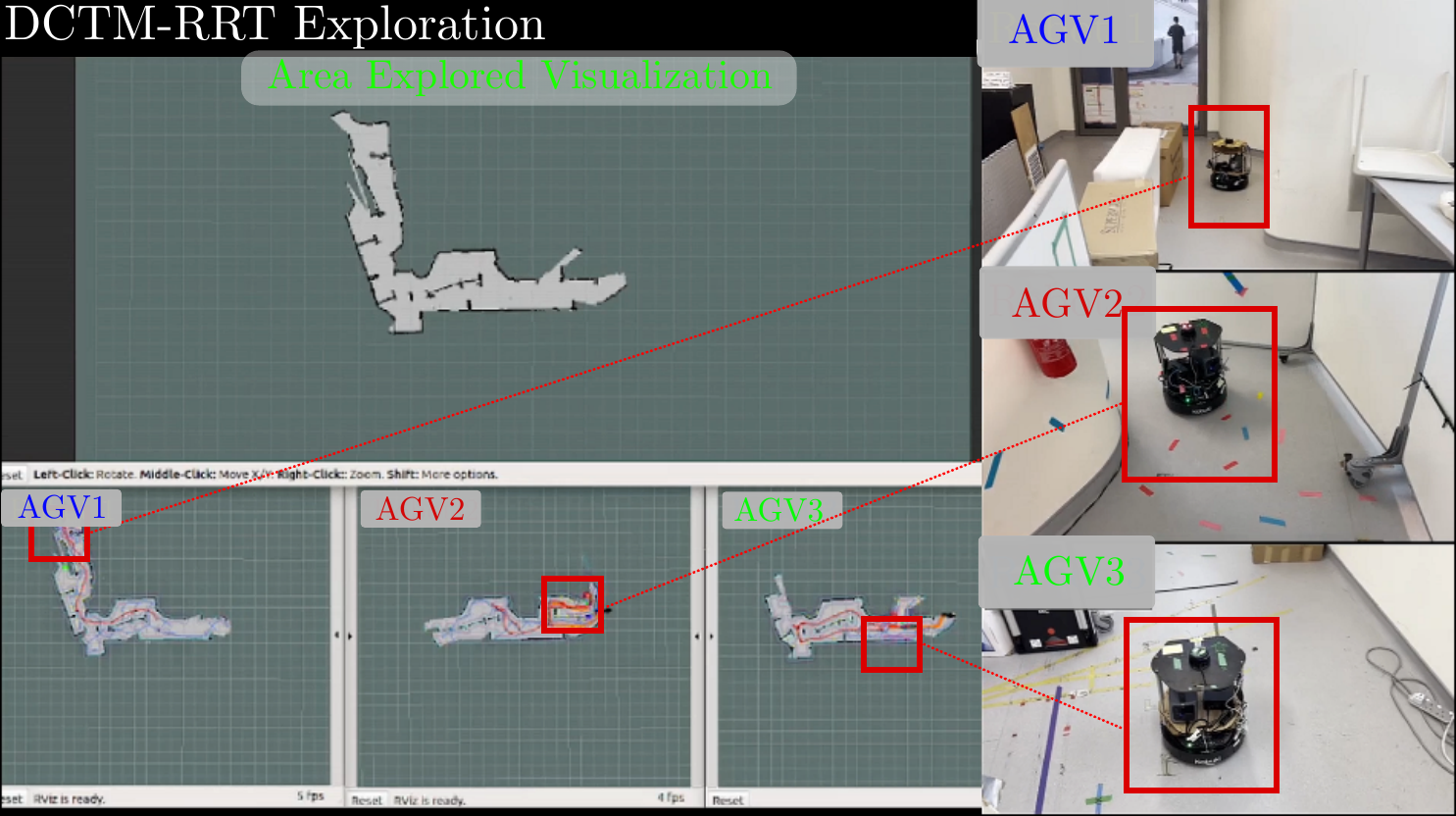} 
	\vspace{-0.2cm}
	\caption{An example of exploration using three AGVs with the DCTM-RRT strategy. The DCTM-RRT exploration strategy uses communication-aware techniques to exchange position information of neighboring AGVs and frontier partition for performing distributed exploration. These techniques, combined with an attempt-based goal assigner, are able to explore unknown areas quickly and collaboratively in a distributed manner.}
	\label{fig:explorationExample}
\end{figure}
\vspace{-0.05cm}

With advancements in communication, computation, and hardware sensors, the distributed architecture has started to gain interest from various robotic experts.
These key enablers have granted researchers the ability to implement a plethora of distributed architectures, promoting the autonomy of AGV in the exploration scene. 
A detailed survey of these approaches can be found in~\cite{Placed2023Survey}, \cite{Lluvia2021Active}, \cite{wang2025survey}, and \cite{brugali2025mobile}'s works.
In~\cite{Fox2006Distributed}'s work, Fox et al. have proposed one of the earliest distributed exploration techniques, leveraging shared maps as well as estimating other AGV's locations.
Meanwhile, \cite{Bravo2017distributed} have proposed distributed exploration techniques by distinguishing obstacles and being able to guarantee the exploration process in finite time.
\cite{Yu2021Smmr} have proposed a distributed exploration technique using potential fields along with a locally map-merging technique that provides AGV with a merged map for exploration. 
Simultaneously, with the recent advancement of machine learning, Fan et al. ~\cite{Fan2020Distributed} have incoporated reinforcement learning with rich environment detail and lastly demonstrated it through experimental results.
\cite{Hu2020Voronoi} have adapted the idea of Voronoi zone and performed partitioning on the exploration zone to improve coordination between AGVs in the exploration mission. 
A comparable idea is presented in \cite{wen2025rapid}, which demonstrates that partitioning enhances the overall exploration efficiency of the robotic fleet.
Recently, \cite{Zhou2023RACER} introduced RACER, a fully decentralized multi-UAV exploration strategy that divides the workspace through online grid decomposition and balances the coverage workload as a capacitated vehicle routing problem, achieving asynchronous coordination with minimal communication.
\cite{ning2024hms} integrated a hybrid multi-strategy RRT with Voronoi-based partitioning and market-based task assignment; however, it still depends on real-time merging of local maps for fleet coordination.
\cite{pongsirijinda2024distributed} and \cite{pongsirijinda2025mef} further developed potential-field and entropy-field-based distributed exploration under limited communication constraints, with the latter allowing map exchange only within a high-speed communication range. 
\cite{jia2025unlocking} enhanced the exploration capabilities of ground robots through multiresolution topological mapping. 
In contrast to these approaches, DCTM-RRT eliminates the need for map exchange, relying exclusively on the sharing of lightweight pose, goal, and frontier-point information.
Likewise, exploration-focused competition such as the DARPA challenge has nurtured a few sophisticated strategies such as CERBERUS~\cite{tranzatto2022cerberus}, CSIRO~\cite{hudson2024heterogeneous}, MARBLE~\cite{ohradzansky2022multi}, etc~\cite{agha2021nebula2,roucek2021system2}.
These studies all focus on certain aspects of distributed exploration using multiple AGVs, and we will explain the challenges next.

By summarizing previous literature, the main challenges of multi-robot exploration using the distributed method are often related to the following components: (1) decentralized autonomy, (2) communication, (3) robustness, and (4) collaborativeness.
In a decentralized autonomous system, it is vital for the AGV to make individual decisions on exploring certain parts of the map based on locally perceived data. 
In addition, communication can be either a soft or hard constraint in the exploration environment, which will affect the optimality of the exploration task assigned.
Meanwhile, the robustness of the exploration strategy allows AGV to carry out exploration tasks seamlessly regardless of any complications, such as terrain, human, or hardware failure.
Lastly, collaborativeness denotes how the AGVs work together to perform an exploration mission with less overlap.
Despite the significant advancements made, there remains a threefold research gap in the current literature. Firstly, communication-aware exploration, which involves AGVs explicitly considering limited or intermittent connectivity instead of presuming a consistently available channel, is still relatively under-explored for ground-robot fleets.
Recent studies, such as~\cite{pongsirijinda2025mef}, have begun to tackle this issue but still necessitate conditional map exchange when robots are within proximity to one another.
Secondly, the exploration of multi-robot systems using RRT has predominantly been structured around a centralized framework~\cite{Umari2017Autonomous} or a hybrid model that requires real-time integration of local maps~\cite{ning2024hms}, or it relies on a globally merged map for coordinating frontier allocation~\cite{Yu2021Smmr,pongsirijinda2024distributed}. In contrast, a fully distributed RRT approach that completely eliminates the need for map exchange has not been thoroughly investigated.
Lastly, existing distributed systems that bypass map merging, such as~\cite{Zhou2023RACER}, generally rely on complex, application-specific coordination techniques (for instance, grid decomposition and vehicle-routing-based workload balancing for aerial swarms) that are not easily applicable to ground-vehicle fleets operating on a shared TF tree. To address this gap, DCTM-RRT has been developed, integrating RRT-based frontier detection with a lightweight relative pose transformation and Voronoi-like frontier partitioning, which does not require a centralized decision-maker or any form of map exchange between AGVs. Table~\ref{tbl:sotaComparison} provides a summary of this positioning in relation to the previously discussed methods.

\begin{table}[ht]
		\footnotesize
		\caption{A qualitative examination of DCTM-RRT concerning modern distributed and decentralized multi-robot exploration methods, based on the architectural specifics outlined in each relevant publication.}
		\begin{center}
			\begin{tabular}{@{}p{1.9cm}p{0.5cm}p{1.6cm}p{2.6cm}p{2.9cm}@{}}
				\toprule
				\textbf{Method} & \textbf{Year} & \textbf{Architecture} & \textbf{Frontier / Planning basis} & \textbf{Inter-robot data shared} \\ \midrule \hline
				RRT~\cite{Umari2017Autonomous} & 2017 & Centralized & RRT frontier detection & Full map/costmap to central server \\
				SMMR~\cite{Yu2021Smmr} & 2021 & Distributed & Potential field & Full submaps (Cartographer merge) \\
				RACER~\cite{Zhou2023RACER} & 2023 & Decentralized & Hierarchical viewpoint planning + VRP & Grid partition state (asynchronous) \\
				Distributed potential field~\cite{pongsirijinda2024distributed} & 2024 & Distributed & Potential field & Noise-augmented submaps \\
				HMS-RRT~\cite{ning2024hms} & 2024 & Hybrid & RRT + Voronoi + market-based assignment & Real-time merged local maps \\
				MEF-Explore~\cite{pongsirijinda2025mef} & 2025 & Distributed & Entropy field & Positions always; maps only in high-speed range \\
				\rowcolor[HTML]{9AFF99} DCTM-RRT (Proposed) & -- & Distributed & RRT + relative pose transform + partition & Positions, goals, and frontier points only (no map) \\ \bottomrule
			\end{tabular}
			\label{tbl:sotaComparison}
		\end{center}
\end{table}

This comparison is qualitative and focuses on the features of each method as described in their published works. 
A direct and controlled empirical comparison of DCTM-RRT with the latest methods, conducted under the same hardware, software, and environmental condition, is currently out of the scope of this paper.
The exception in Table~\ref{tbl:sotaComparison} is MEF-Explore~\cite{pongsirijinda2025mef}, which we were able to benchmark with DCTM-RRT due some many similarities of simulation configuration.
Hence, we want to highlight that a valid benchmark requires a direct and fair comparison such as the AGV hardware, sensor suite, ROS distribution/version, and simulation environment must be consistent across all methods. 
This ensures that any observed performance differences can be attributed solely to the exploration strategy, rather than variations in the underlying software or robot platform.
Many of the latest methods listed in Table~\ref{tbl:sotaComparison} were created for ROS versions and simulator setups that do not align with our current TurtleBot~2/ROS~1 (Kobuki) deployment.
Conducting a quantitative comparison with these newer methods without first establishing a comparable setup would lead to an unfair and potentially misleading evaluation. 
Therefore, we suggest investigating using same platform with this controlled empirical benchmarking to be included in our future work (Section~\ref{sec:conclusion}).

With these factors and consideration in mind, we propose a distributed and communication-aware temporal memory-based RRT (DCTM-RRT) exploration strategy that is resilient and capable of executing exploration tasks with effective communication, outperforming current leading methodologies.
It is important to note that this builds upon our earlier research~\cite{Lau2022Multi}, which exclusively concentrated on a centralized method and demonstrated robust performance in extensive unknown environments.
In past work, we have introduced a centralized temporal memory-based RRT exploration approach.
This method involves time-regulated exploration tasks with flexible durations allocated to each waypoint, while the memory aspect keeps track of previously visited waypoints to prevent retracing steps.
In this study, we have developed a distributed architecture that minimizes the information exchanged among AGV fleets, ensuring that each AGV only needs essential information to collaborate effectively in exploration using this distributed framework.
We operate under the assumption that each robot's initial position is known to the others during the initialization phase, and that each robot is capable of keeping track of the neighboring robots' last known positions while carrying out the exploration mission.
The exploration waypoints are determined based on the highest revenue potential, which can lead to a greedy approach and result in being trapped in local minima. To address this, we have introduced several parameters to enhance revenue output and alleviate the local minima issue.
In addition, we have introduced a local relative pose transformation that helps convert frontiers and neighboring lists without relying on the global Transform (TF) tree.
Next, using the partition method, we can divide the frontiers into different exploration zones according to the AGVs' positions, which further distributes the exploration process.
Meanwhile, the past trajectory of the neighboring AGV will be taken into consideration when assigning goals to minimize the assignment of a frontier that is close to the neighboring AGV's trajectory.
We have performed simulations comparing them with existing exploration strategies as well as deployments in the real world to examine their effectiveness.
An example of the DCTM-RRT exploration can be illustrated in Fig.~\ref{fig:explorationExample}.

The contributions to our work can be listed as follows:
\vspace{-0.32cm}
\begin{itemize}
	\item We have proposed a DCTM-RRT exploration strategy that is robust and efficient (in terms of time and distance traveled) compared to existing 2D multi-robot exploration strategies. \vspace{-0.23cm}
	
	\item We have developed a communication-efficient exploration strategy that solely depends on the positions and goals of neighboring robots, thereby reducing the necessity to explore in environments with restricted communication.	\vspace{-0.23cm}
	
	\item We have demonstrated through experimentation that the proposed DCTM-RRT exploration can consistently carry out exploration tasks without failure, even as the number of fleets increases. \vspace{-0.23cm}
\end{itemize}

The remainder of this paper can be organized in the following sequence: 
In Section~\ref{sec:architecture}, we introduce the terminology used and the architecture of the DCTM-RRT exploration strategy.
Next in Section~\ref{sec:DCTMRRT}, details of the DCTM-RRT exploration strategy implemented in AGV are presented. 
Subsequently, in Section~\ref{sec:simulation}, we study the effects of different revenue calculations, data transmission during exploration, and benchmarking them against existing methods.
In Section~\ref{sec:deploymnet}, we perform experimental study on DCTM-RRT exploration strategy in a real-world environment. 
Lastly, in Section~\ref{sec:conclusion}, DCTM-RRT exploration strategy is concluded and we will discuss its future works and potential enhancement.

\section{Overview of Exploration Strategy}
\label{sec:architecture}
\subsection{Preliminary Terminology}
\label{subsec:preliminary_term}
This section presents the preliminary terminology used in the DCTM-RRT exploration.
Note that these variables will be further explained in Section~\ref{sec:DCTMRRT}, and we have provided a suggested value for some variables that were not systematically tuned or optimized.
The overall view of terminology are presented as follows in Table~\ref{tbl:variable}:
\begin{table}[h]
	\footnotesize
	\caption{The variables used in DCTM-RRT exploration strategy}
	\begin{center}
	\begin{tabular}{@{}cl@{}}
		\toprule
		\textbf{Variable} 		& \textbf{Description} \\ \midrule
		\hline
		$X$ 			& \begin{tabular}[c]{@{}l@{}}2D Occupancy map that divides map into cells, represented \\ by a set of values $\{-1,0,100\}$ that denote free, occupied, \\ and unknown region.\end{tabular} \\
		$C$ 			& \begin{tabular}[c]{@{}l@{}}Navigation cost for a AGV to traverse from current position\\ to a given frontier.\end{tabular} \\
		$I$      		& \begin{tabular}[c]{@{}l@{}}Information gain value of from the radius area of a frontier\\ by counting the number of unknown cells using $infoGain()$ function.\end{tabular} \\
		$F$ 		& \begin{tabular}[c]{@{}l@{}}List of frontiers $x_{f p}$ clustered from unknown area \\using mean shift clustering.\end{tabular} \\ 
		$x_{G_{\{1,...,n\}}}$ 	& \begin{tabular}[c]{@{}l@{}}Goal assigned list to the respective $\text{AGV}_{\{1,...,n\}}$. \end{tabular} \\
		$rp_{dist}$   & \begin{tabular}[c]{@{}l@{}} The vector list shows the distance between each \\ AGV's current position and a frontier. This can\\ also be used to calculate the distance between each \\ assigned frontier and AGV's current position.\end{tabular}\\
		$t_{gs}$		& \begin{tabular}[c]{@{}l@{}}The time when a frontier goal $x_{fp}$ is being assigned \\to an AGV.\end{tabular} \\
		$t_{ge}$		& \begin{tabular}[c]{@{}l@{}}The expected duration for an AGV to reach a \\ frontier goal $x_{fp}$.\end{tabular} \\
		$\textbf{P}$	& \begin{tabular}[c]{@{}l@{}}The current pose of the AGV in a given map $X$.\end{tabular} \\
		$\textbf{L}$	& \begin{tabular}[c]{@{}l@{}}The list of frontiers $x_{fp}$ that are closest to the AGV.\end{tabular} \\
		$\textbf{H}$	& \begin{tabular}[c]{@{}l@{}}List of other AGVs' trajectory broadcasted during \\exploration sorted by time stamp.\end{tabular}\\
		$l$				& \begin{tabular}[c]{@{}l@{}}Range of LiDAR for detecting obstacles.\\
													Suggested 80\% of max LiDAR distance.\end{tabular}\\
		$k$				& \begin{tabular}[c]{@{}l@{}}The function for calculating total yield given a frontier $X_{f p}$\\ by considering information gain $I$ and navigation cost $C$.\end{tabular}\\
		$\textbf{R}$	& \begin{tabular}[c]{@{}l@{}}List of revenue values corresponding to the filtered frontier \\generated using revenue function $k$.\end{tabular}\\
		$\alpha$	& \begin{tabular}[c]{@{}l@{}}The constant weight (ranged 0.1 to 5.0) for adjusting \\information gain $I_{x_{fp}}$ given a frontier.\\ 
		(Suggested 3.0)\end{tabular}\\
		$\beta$	& \begin{tabular}[c]{@{}l@{}}The constant threshold distance for maximum navigation \\cost. Suggested is 2--3$\times$ of the laser scan distance.\end{tabular}\\
		$\psi$	& \begin{tabular}[c]{@{}l@{}}The weight for controlling the scale of linearity for the\\ hysteresis function $h_{rad}$ for revenue calculation. \\
		(Suggested 1.5) \end{tabular}\\
		$T_{\text{rec}}$	& \begin{tabular}[c]{@{}l@{}}Time threshold for determining the triggering of the stuck \\detection module (Suggested 30.0~s).\end{tabular}\\ \bottomrule
	\end{tabular}
	\label{tbl:variable}
	\end{center}
\end{table}

\begin{figure*}[h]
	\centering
	\vspace{-0.1cm}
	\includegraphics[width=0.93\textwidth]{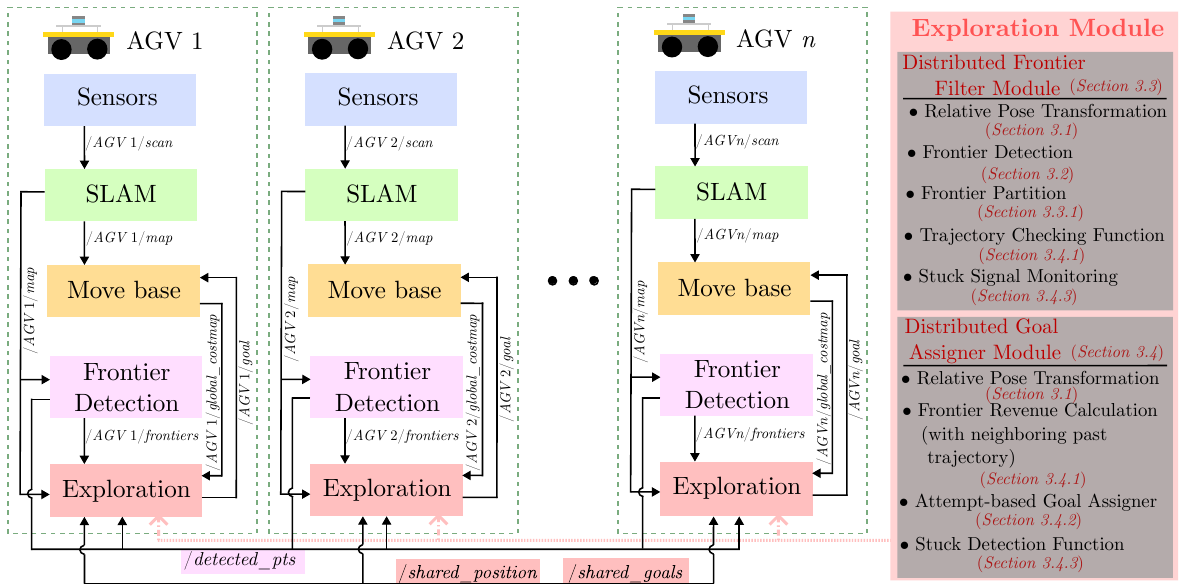} 
	\vspace{-0.2cm}
	\caption{The architecture of DCTM-RRT exploration strategy for n number of AGVs. Each AGV operates its own SLAM, Move base, Frontier Detection, and Exploration modules locally. The Exploration Module (right) consists of a Distributed Frontier Filter Module and a Distributed Goal Assigner Module, which coordinate via three shared ROS topics (`\textit{/detected\_pts},' `\textit{/shared\_position},' `\textit{/shared\_goals}') requiring minimal bandwidth.}
	\label{fig:architecture}
	\vspace{-0.26cm}
\end{figure*}
The proposed ranges outlined previously derive from physically grounded heuristics rather than depending exclusively on an empirical grid search that simultaneously optimizes all parameters, which is a prevalent methodology based in frontier-based exploration literature~\cite{Umari2017Autonomous,Yu2021Smmr}.
For instance, $\beta$ is directly linked to the sensing hardware, which we configure it to 2 to 3$\times$ the laser scan range guarantees that the cost function penalizes frontiers that are significantly beyond the AGV's current sensing horizon, rather than an arbitrarily selected distance. 
The parameter $\alpha$ is constrained to the range of $[0.1,..., 5.0]$ to ensure that the information-gain term $I_{x_{fp}}$ does not overshadow the navigation-cost term $C(x_{fp})$ by more than approximately one order of magnitude.
Through preliminary trials conducted on Map A, $\alpha=3.0$ was determined to effectively balance the exploration of information-rich frontiers with the avoidance of excessive travel distance. 
Some other parameter choice are further elaborated in Section~\ref{sec:DCTMRRT}. 
Among these parameters, we have conducted a systematic sensitivity analysis solely for $\psi$ (Section~\ref{subsec:parameterStudy}, Fig.~\ref{fig:Sim1_result}), as it most directly influences the configuration of revenue landscape near the hysteresis boundary, thus having the most significant observed impact on exploration time. 
Due to the limitation of context, a comprehensive joint sensitivity analysis encompassing $\alpha$, $\beta$, and $T_{\text{rec}}$ was beyond the scope of the current simulation campaign and is recognized as a specific avenue for future research (Section~\ref{sec:conclusion}).

\subsection{System Architecture}
\label{subsec:systemarchitect}
In this subsection, we will present the architecture of the DCTM-RRT exploration strategy as illustrated in Fig.~\ref{fig:architecture}.
It employs a distributed computing architecture, where frontier detection, filtering, and assignment are executed locally within the AGV's local compute unit.
A key feature of the proposed DCTM-RRT exploration strategy is the exchange of AGV position information solely during exploration tasks.
In contrast to other existing methods that primarily rely on the exchange of submaps, which can result in higher communication costs and may not be suitable for communication-constrained AGV fleet configurations.
When compared to the previous centralized approach~\cite{Lau2022Multi}, this architecture has transitioned the exploration stack to local computing units, effectively eliminating the need for a centralized compute unit.
This includes modules for frontier detection, frontier filtering, and exploration.
To compensate for the absence of a centralized server, the proposed DCTM-RRT requires the exchange of specific information to facilitate collaborative exploration missions.
Rather than broadcasting topics that demand significant bandwidth, such as submaps, the DCTM-RRT exploration strategy is designed to require the AGV to share only three common topics: ``/\textit{detected\_pts}'' (from the frontier detection module), ``/\textit{shared\_position}'' (from the exploration module), and ``/\textit{shared\_goals}'' (from the exploration module).
These topics necessitate less data for transmission, allowing the AGV to perceive the current positions and goals of other AGVs based on known initial positions.
This exploration strategy presumes that all AGVs will start from similar positions and have communication enabled prior to the commencement of exploration.
It is important to note that all AGVs within the same fleet utilize the same Simultaneous Localization and Mapping (SLAM) methods, specifically Gmapping~\cite{Abdelrasoul2016quantitative} and SMMR's modified version of Cartographer~\cite{Yu2021Smmr}.

In addition, several modules have been implemented to address the distributed nature of exploration strategy, including stuck detection module, relative pose transformation, and past trajectory cost function. 
To begin with, the frontier filtering module has been enhanced to a distributed filter module, which now includes three new functions: trajectory checking function, frontier partition, and relative pose transformation.

The frontier partition function is designed to segment the frontier based on the positions of neighboring AGVs for the allocation of exploration zones.
Relative pose transformation facilitates the conversion of frontiers from neighboring AGVs to the local TF frame, rather than depending on the TF tree, which may encounter connection problems such as disconnections and unstable links.
Next, we have the revised distributed assigner module, which serves as the goal decision-making module for an AGV selecting frontiers to explore.
This module comprises two additional functions: the trajectory checking function and the stuck detection module.
The trajectory-checking function is utilized to record the trajectories of other AGVs to eliminate frontiers that are too close to those trajectories.
The stuck detection module temporarily disables the partitioning of frontiers locally if an AGV has not selected a goal for a specified duration, indicating it may be stuck or that there are no available frontiers.
These modifications represent the transition from a centralized RRT exploration strategy to a distributed architecture.

The communication-aware feature of our proposed DCTM-RRT exploration primarily focuses on two key aspects: architecture-level awareness and fault tolerance.
The architecture-level awareness in the DCTM-RRT exploration aims to reduce the communication load among the fleet of AGVs by sharing only three lightweight topics (`/\textit{detected\_pts},' `\textit{/shared\_position},' `\textit{/shared\_goals}') at a low frequency.
This results in an average of $151.67\pm13.96$~KB per AGV over a duration of 120~s.
Furthermore, the fault tolerance mechanism operates based on the last known location of the AGV when communication is lost, enabling the AGV to continue its exploration without the need for a live connection.
Some literatures including those referenced in citations~\cite{gao2022MeetingMerge,cao2025uwblocal,cao2025uwblimitComm} have conducted comprehensive investigations into communication-constrained multi-robot exploration systems.
These studies have demonstrated that operating under limited communication bandwidth does not adversely affect the operational quality of multi-robot systems.

In the upcoming section, we will delve into the details of the DCTM-RRT exploration strategy.

\section{Distributed and Communication-Aware Temporal Memory-Based RRT Exploration}
\label{sec:DCTMRRT}

\begin{figure}[h]
	\centering
	\vspace{-0.1cm}
	\includegraphics[width=0.56\textwidth]{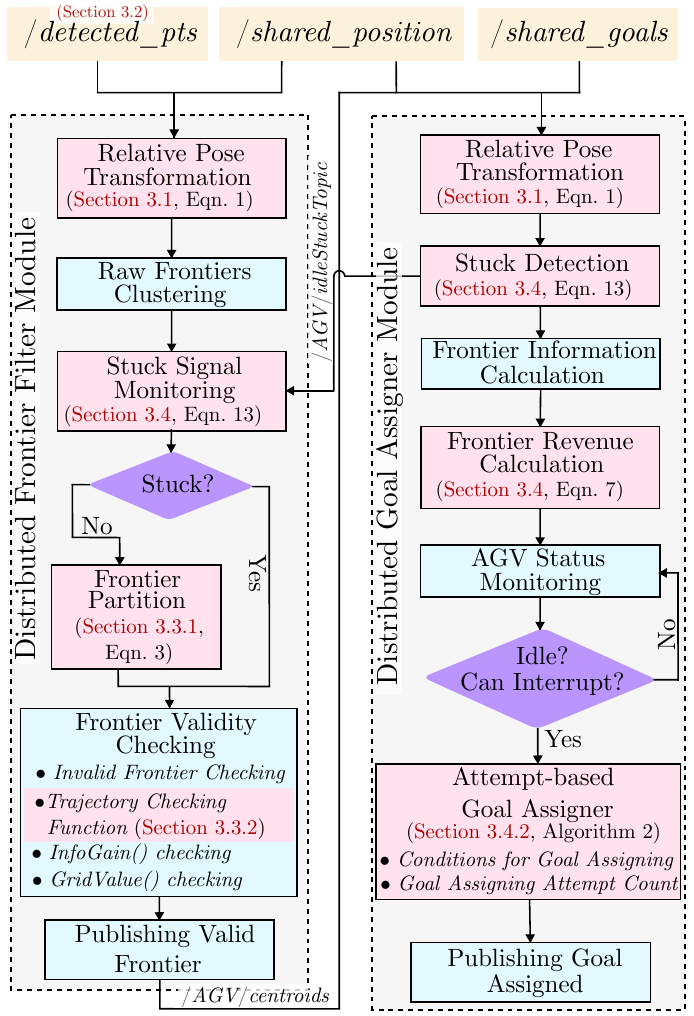} 
	\vspace{-0.2cm}
	\caption{The data processing pipeline of the DCTM-RRT exploration strategy. Note that the block highlighted in red denotes the contributions of this paper in converting TM-RRT exploration to distributed strategy.}
	\label{fig:explorationModule}
	\vspace{-0.26cm}
\end{figure}

In this section, we will explain the modules used in the DCTM-RRT exploration strategy. 
An overall process of the exploration modules is depicted in Fig.~\ref{fig:explorationModule}.
We will focus on the two main components of DCTM-RRT exploration strategy, which are the distributed filter and the distributed assigner module. 
It has been arranged into four subsections (highlighted in Fig.~\ref{fig:explorationModule} as red color), which are (1) relative position transformation,(2) RRT Frontier detection, (3) distributed frontier filter module, and (4) distributed goal assigner module.

\subsection{Relative Pose Transformation for Conversion of AGV's Pose}
The core function of enabling distributed exploration without engaging computationally expensive modules such as map-merging has been removed to allow each AGV to perform minimal communication. 
Without map-merging module, the use of relative position transformation is crucial for AGVs to exchange information such as neighboring AGVs' detected frontiers, goals, and positions. 
By introducing relative pose transformation, each AGV would only need to exchange pose information after initializing their original starting pose. 
Compared to exchanging the occupancy grid between AGVs, performing transformations on a list of points is rather straight-forward and consumes less network bandwidth compared to merging submaps between AGVs.
This leads to minimal information exchange between AGVs instead of exchanging submaps.

Considering the following scenario: AGV $a$ has been given AGV $b$'s pose, and AGV $a$ wants to convert AGV $b$'s pose to its local frame without connecting TF tree frame.
The AGV $a$ has prior information about the AGV $b$'s initial pose, just as the AGV $b$ has prior information about the AGV $a$'s pose.
After AGV $a$ has been engaged in exploration for some time, AGV $b$ has sent its latest pose (in its local frame).
In order to transform the AGV's latest pose $\textbf{p}_{b}$ into AGV $a$'s frame, AGV $a$ would have to perform the following pose transformation:
\begin{equation}
	\textbf{p}_{ba} = \textbf{p}_{b0}^{-1}\cdot \textbf{p}_{b} \cdot \textbf{p}_{a0}
	\label{eqn:relativePoseTransform}
\end{equation}
where $\textbf{p}_{b0}$ is the initial pose for AGV $b$ and $\textbf{p}_{b}$ is the AGV $b$'s current pose.
The $\textbf{p}_{a0}$ denotes the AGV $a$'s initial pose. 
By using Equation~(\ref{eqn:relativePoseTransform}), it can transform AGV $b$'s latest pose locally.

In short, the relative pose transformation is capable of transforming neighboring AGV's pose to the AGV local frame seamlessly.
Moreover, the transformation of pose information is not limited to AGV's position; it can also be used with AGV's assigned goal as well as the detected frontiers. 
Hence, AGV will only perform these transformations when it receives poses from other neighboring AGVs in the network, should there be communication established between AGVs.
If there is communication drop, last received of neighboring AGV's pose information will be used for determining the AGVs' exploration zone.

\subsection{RRT Frontier Detection } 
\begin{figure}[h]
	\centering
	\vspace{-0.1cm}
	\includegraphics[width=0.88\textwidth]{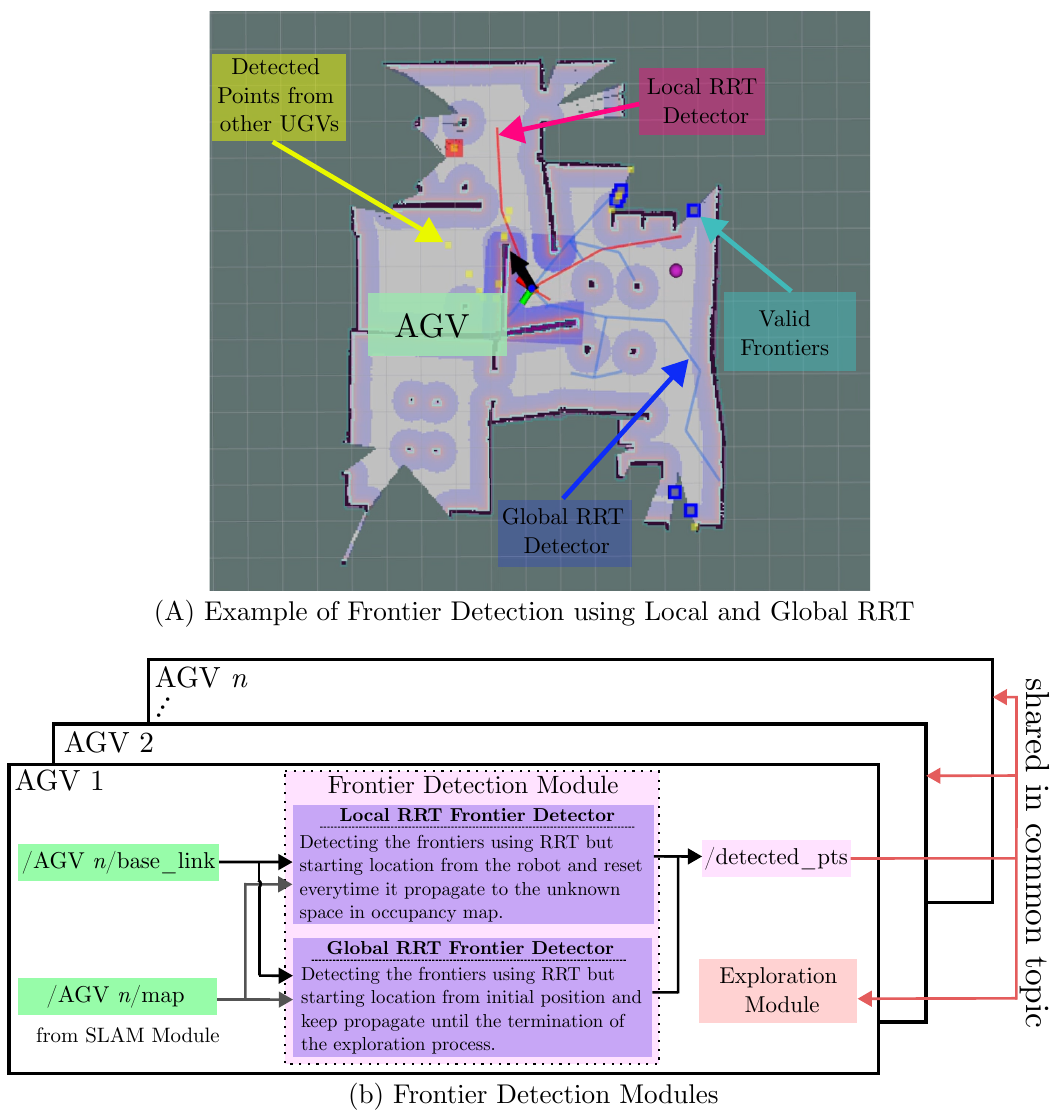} 
	\vspace{-0.2cm}
	\caption{The (a) local and global RRT frontier detection method using a local submaps as well as (b) an overview of frontier detection module architecture implemented in DCTM-RRT exploration strategy.}
	\label{fig:frontierDetection}
	\vspace{-0.26cm}
\end{figure}

In this subsection, we will elaborate the detection of frontier using RRT module.
Frontier detection is conducted on a local map of each AGV using RRT, which is originally proposed by \cite{Umari2017Autonomous}. 
Each AGV will have two RRT frontier detection modules, which serves two different purposes of detecting frontier (global and local RRT detector).
The first RRT frontier detection module is known as local frontier detector will propagate itself from the AGV's current position until it reach an unknown space and mark it as frontier.
Meanwhile, the second one is global RRT frontier detection module, which propagate itself from the robot's initial starting location until it reaches unknown space.
The main difference between these two modules is the local RRT frontier detection module is memory-less and will reset itself whenever it detected an unknown space and restart from updated robot latest position. 
Meanwhile, the global RRT frontier detector will propagate other branches even if it detected new frontier and continue to propagate until it detects next unknown space. 
A simple illustration of the RRT detecting frontier is presented in Figure \ref{fig:frontierDetection}.

Using both global and local RRT detector, it is able to detect the near unknown space (through local RRT detector) and far unknown space (global RRT detector) in the local map instead of the global map.
To further assist the frontier detection as a multi-robot configuration, each AGV also shares its detected points with neighboring AGVs for faster collaboration on exploration progress.
These detected points will be partitioned according to the AGV's current location in the distributed frontier filter module. 
The details of distributed frontier filter module will be described in next sub-section.

\subsection{Distributed Frontier Filter Module}
In this subsection, we describe the particulars of distributed filter module, which are (1) potential frontier partitioning and (2) potential frontier filtering.
Before these two processes took place, there is a clustering of detected points from RRT detector using mean-shift clustering from~\cite{Cheng1995Mean} to group similar frontier points.
A related RRT-based frontier detector combined with mean-shift-pruned candidates was recently proposed for single-robot exploration by~\cite{wang2023autonomous}, underscoring the broader applicability of this frontier-refinement approach beyond the distributed multi-robot setting are studied here.
\begin{equation}
	\textbf{L}_q = \{x_{fp_i} \in \textbf{F} : q = \underset{j \,\in\, \{1,...,n\}}{\arg\min} \ \text{d}(x_{fp_i}, x_j)\}
	\label{eqn:frontier_partition}
\end{equation}
where $\textbf{L}_q$ represents the collection of frontiers allocated to AGV $q$, $d(·,·)$ signifies the Euclidean distance, $x_{fp_i}$ refers to the $i$-th frontier candidate, and $x_{j}$ indicates the current position of AGV $j$. 
In simpler terms, a frontier is part of $\textbf{L}_q$ if AGV $q$ is the closest among all AGVs to that frontier. 
This concept aligns with the Voronoi partition principle: each frontier is assigned to its nearest robot.
Through this method, it can always assign the closest frontier to the AGV, as long as the AGV is within the communication range. 
If there is no other neighboring AGVs, AGV would only consider the frontier it detected locally and carry on exploration independent of other AGVs.

Meanwhile, those filtered frontiers belonging to other AGVs will be preserved and included in the next iteration. 
Here, $\textbf{L'}$ represents the remaining frontier points that will become accessible if there are no nearby closed potential frontiers.
Meanwhile, the frontier point in $\textbf{F}$ that is not included in $\textbf{L'}$ will be designated to $\textbf{L}_{q}$.
The list $\textbf{L'}$ used to temporarily store the filtered list can be formulated as follows:
\begin{equation}
%
%
\textbf{L'} = \textbf{F} \setminus \textbf{L}_q, \quad \text{such that} \quad \textbf{L}_q \cup \textbf{L'} = \textbf{F} \quad \text{and} \quad \textbf{L}_q \cap \textbf{L'} = \emptyset
	\label{eqn:soft_filterList}
\end{equation}
which implies $\textbf{L}_q \cap \textbf{L'}$ and $\textbf{L}_q \cup \textbf{L'} = \textbf{F}$ as a result. 
	The current phrasing merely conveys the condition of disjointness and asserts that $\textbf{L'}$ is a subset of $\textbf{F}$.
The advantage of frontier partitioning is that an AGV will exclusively investigate its designated area and refrain from venturing into other regions, given any adjacent frontiers exist within that area.
The reason for keeping the soft-filtered list is to allow AGV to explore previously unknown area that has not been traversed. 
If an AGV region belongs to an area that has been fully explored and there are no more frontiers available, soft filtered frontier will be activated as valid frontier using stuck recovery module.
The stuck recovery module will temporarily disable the partition function of frontier list, $\textbf{F}$ and adding back the $\textbf{L'}$ to the $\textbf{F}$ for further processing in order to continue perform exploration until there is no frontiers left.

\subsubsection{Potential Frontier Filtering: } 
To determine the frontier validity, we have used the functions such as \textit{gridValue}() and \textit{infoGain}() from \cite{Umari2017Autonomous,Lau2022Multi}'s work. 
The \textit{gridValue}() functions retrieve the grid value from occupancy grid and output in $\{-1, 0, 100\}$. 
Meanwhile, \textit{infoGain}() uses the centroid (clustered detected points from RRT detector) and calculates the quantity of unknown cells within the radius.
Since we do not have global map information (merged map), these functions are computed at the local map level.
The $gridValue()$ function that output  can be defined as following:
\begin{equation}
gridValue(c_x, c_y) = \max \left\{ \text{grid\_value}(x_i, x_j) \;\middle|\;
\begin{array}{l}
	\mathbf{X}_{\min} \leq i, j \leq \mathbf{X}_{\max}, \\[6pt]
	\sqrt{(i - c_x)^2 + (j - c_y)^2} \leq d
\end{array}
\right\}
\label{eqn:gridValue}
\end{equation}
where it considers the range of $i$ and $j$ and returns the value in the occupancy grid using the grid\_value($x_i, x_j$) function. 
$(c_x, c_y)$ denotes the input point for querying the occupancy grid.
The main purpose is to obtain the maximum value within a rectangular region of $\mathbf{X}_{\min} \leq i, j \leq \mathbf{X}_{\max}$, to ensure the input point does not fall near an obstacle. 
The function grid\_value($x_i, x_j$) iterates over this index range and returns the corresponding occupancy value for each queried cell.
In the proposed DCTM-RRT, $d$ is defined as 0.3~m, which is identical to the clustering value. 

To reduce communication overhead between AGVs, each AGV's odometry is published every $0.2$ second, or every $0.25$m traveled using a common topic, ``\textit{/shared\_position}'' among the AGVs.
It is important to recognize that this can be adjusted to achieve greater sparsity, which would enhance memory management during extended exploration periods. The optimization of this configuration will be addressed in future research.
Currently, each odometry is stored for around $5$ minutes to conserve memory over long exploration times.
Distances between the list of odometry $\textbf{H}_{q=\{1,...,n\}}$ and laser scan range $l$ (same laser scan range distance range as the SLAM) will be used to determine the validity of potential frontier using the following equation:
\begin{equation}
v_{x_{f p}} = \left\{\begin{matrix}
	true & \text{iff } min(\left \| x_{fp} - \textbf{H}_{q=\{1,...,n\}}\right \|) < l\\ 
	false & \text{otherwise}
\end{matrix}\right. ,
\label{eqn:valid_trajectory}
\end{equation}
where $l$ denotes the laser scan range, and it depends on the AGV's type of laser sensors.
The main objective is to filter out the potential frontiers that have appeared in the proximity of AGV's lists of odometry $\textbf{H}$. 
Note that Equation~(\ref{eqn:valid_trajectory}) is active only when a potential frontier appears in another AGV's list of odometry (transformed odometry) when performing filtering.
Example of the frontier partition from a global perspective can be illustrated as follows (Figure~\ref{fig:frontierPartition}):
\begin{figure}[h]
\centering
\vspace{-0.1cm}
\includegraphics[width=0.46\textwidth]{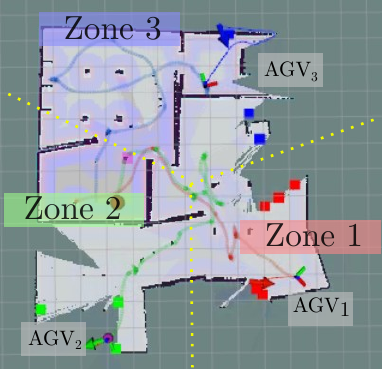} 
\vspace{-0.2cm}
\caption{Example of frontier partition among 3 AGVs, which each AGV (color-coded in red, green, and blue for each partition) will assign goal based on the partitioned frontier.}
\label{fig:frontierPartition}
\vspace{-0.26cm}
\end{figure}

By combining partition and filtering module, we can formulate the process of distributed frontier filtering of an AGV as shown in Algorithm~\ref{alg:dist_Filtering}. 
As shown in the algorithm, the input will be ``\textit{detected\_pts}'' from the RRT detector and neighboring AGVs and process it to be ``\textit{valid\_centroid}.''
The  ``\textit{valid\_centroid}'' will be used to calculate the revenue and determine goal for assigning the AGV to perform exploration.

\begin{algorithm}[ht]	
\caption{Distributed Frontier Filtering Algorithm}
\label{alg:dist_Filtering}
\fontsize{8pt}{8pt}\selectfont
\KwData{\textit{detected\_pts }$x_{fp}$, \text{AGV's trajectory }$\textbf{H}_{q}$}
\KwResult{\textit{valid\_centroid} $\textbf{x'}_{fp}$}
\BlankLine 
\textbf{function} DistributedFrontierFiltering() \BlankLine \vspace{-0.11cm}
1. Initialize variables \BlankLine \vspace{-0.11cm}
2. Transform \textit{/detected\_pts} using Eqn.~\ref{eqn:relativePoseTransform} \BlankLine \vspace{-0.11cm}
3. Perform tracking if the ROS node is active:\BlankLine \vspace{-0.11cm}
\While{ROS not shut\_down}{
	3.1 Check available AGV in the ROS network \BlankLine \vspace{-0.11cm} 
	3.2 Cluster the transformed \textit{/detected\_pts} \BlankLine \vspace{-0.11cm} 
	3.3 Add in the previously filtered frontier \BlankLine \vspace{-0.11cm} 
	\If{len(soft\_filter\_list) $> 0$}{
		raw\_centroid $ = [ \text{soft\_filter\_list, } \text{transformed\_detected\_pts}]$
	}
	\Else{raw\_centroid $ =  \text{transformed\_detected\_pts}$ }
	3.4 Perform partition based on AGV $r$'s condition  \BlankLine \vspace{-0.11cm} 
	\If{AGV $r$ is not stuck}{
		Partition using Eqn.~\ref{eqn:frontier_partition} and store remaining frontier using Eqn.~\ref{eqn:soft_filterList} \BlankLine \vspace{-0.11cm} 
		centroid $= \textbf{L}_{q}$   \BlankLine \vspace{-0.11cm} 
		soft\_filter\_list $ =  \textbf{L}'_{q}$   \BlankLine \vspace{-0.11cm} 
	}
	\Else{centroid = raw\_centroid} 
	3.5 Perform frontier filtering and initializing loop variable, z \BlankLine \vspace{-0.11cm} 
	\While{z $<$ len(centroid)}{
		3.5.1 Check whether centroid[z] is labelled as invalid \BlankLine \vspace{-0.11cm} 
		3.5.2 Check whether centroid[z] is in trajectory using Eqn.~\ref{eqn:valid_trajectory} \BlankLine \vspace{-0.11cm} 
		\If{centroid[z] not in trajectory}{		
			Check centroid[z]'s validity using \textit{infoGain()} \BlankLine \vspace{-0.11cm} 
			Check centroid[z]'s validity using \textit{gridValue()} \BlankLine \vspace{-0.11cm} 
		}
		\If{all conditions not match}{
			Remove centroid[z] from the centroid
		}
		z++
	}
	3.6 Publish centroid $\textbf{x'}_{fp}$ to distributed assigner
}
4. Return \textit{valid\_centroid} $\textbf{x'}_{fp}$. \BlankLine \vspace{-0.11cm}
\end{algorithm}

\subsection{Distributed Goal Assigner Module}
In this subsection, we detail the distributed goal assigner module used to determine assignment of goal via choosing highest revenue frontier, which are (1) frontier revenue calculation with neighboring past trajectory, (2) attempt-based goal assigner, and (3) the stuck detection module.

\subsubsection{Frontier Revenue Calculation with Neighboring Past Trajectory: }
First, we define the \textit{infoGain}() function, which obtain the number of unknown grid in the occupancy grid. 
This is used with the revenue function to determine whether the frontier point has a lot of unknown cells for exploration. The following Equation~(\ref{eqn:infoGain}) denotes the \textit{infoGain}() function:

\begin{equation}
	InfoGain(x_{fp}, r) = \delta^2 \sum_{i \in \mathcal{M}} \mathbf{1}\left( m_i = -1 \land \| x_{fp} - p\| \leq r \right),
\label{eqn:infoGain}
\end{equation}
where $p$ is the query point, $\|p_i - p\|$ refers to euclidean distance while $r$ is the radius used for query. $1(\text{condition}) = 1$ if the cell is equal to $-1$, otherwise 0. 
The output of this function is $I_{x_{fp}}$, which is utilized to determine the revenue of a specific frontier.

Before explaining the working mechanism of the revised cost function, we recall the original revenue function used in~\cite{Lau2022Multi}, $R(x_{f p})$, which is shown as follows:
\begin{equation}
	R\left(x_{f p}\right) =  \left(\alpha h\left(x_{f p}, x_{r}\right) I_{x_{fp}} \times f(x_{f p}, x_{G_{\{1,...,n\}}}) \right) -C\left(x_{f p}\right),
\label{eqn:revenue_function}
\end{equation}
where $I_{x_{fp}}$ is the information gain value from Equation~(\ref{eqn:infoGain}) and $f(x_{f p}, x_{G_{\{1,...,n\}}})$ is the relative distance function. 
$x_r$ is the AGV's current position, and $\alpha$ is the constant weight for adjusting $I_{x_{fp}}$. 
In addition, $x_{G_{\{1,...,n\}}}$ denotes the list of AGV's current goal assigned and  $C\left(x_{f p}\right)$ is the cost function.
In this module, we aim to improve the cost function, $C\left(x_{f p}\right)$ to encourage AGV to actively explore frontier in partitioned exploration boundary.
Although the original concept bears a resemblance to greedy behavior for exploring the closest frontier, but we prefer to retain the information gain part of the equation to balance out the behavior. 
Hence, we want to consider the amount of information about a frontier and the distance cost before computing it as revenue for determining the target for exploration.

Before working on revising the cost function to take in the past trajectory of the neighboring AGV, we first define heuristic distance $d(x_{r},x_{fp})$ as follows:
\begin{equation}
d(x_{r},x_{fp}) = \left \| x_{r} - x_{fp} \right \| ,
\label{eqn:dist_frontier}
\end{equation}
where $x_{r}$ is the AGV's current position and $x_{fp}$ is the given frontier used to calculate the revenue. 
It is calculated based on Euclidean distance and able to compute in almost real-time manner. 

After describing the revenue function and heuristic distance, the past trajectory can be incorporated into the cost function and can be formulated as follows:
\begin{equation}
	C(x_{fp})=\left\{\begin{matrix}
		d(x_{r},x_{fp}) & \text{if } d(x_{r},x_{fp}) < \rho\\
		& \\
		\begin{matrix}d(x_{r},x_{fp}) \times \\
			(1 + \frac{d(x_{r},x_{fp}) - \sigma}{\beta\sigma - \sigma}) k 
		\end{matrix}& \text{if }   \rho \le d(x_{r},x_{fp}) < \beta \rho \\
		& \\
		d(x_{r},x_{fp}) \times  k & \text{otherwise}\\
	\end{matrix}\right. ,
	\label{eqn:cost_function}
\end{equation}
where $\beta$ represents the threshold distance for maximum cost and $\sigma$ denotes the multiplier weight of cost function.
$\rho$ is the threshold distance used to define the cut-off distance for the cost function.
Next, we will examine the $k$ value in the exploration module, that affect the revenue of a given frontier $x_{fp}$.
To define the value of $k$, we formulate the following equation:
\begin{equation}
	k = \frac{h_{x_{r}}}{(h_{rad} \times \psi)},
	\label{eqn:revenueFactor}
\end{equation}
where $h_{rad}$ is the hysteresis radius and $\psi$ is the weight controlling the linearity of the cost function. 
The $h_{x_{r}}$ denotes the weight of the past trajectory. 
This is calculated using the following equation:
\begin{equation}
	{h_{x_{r}} = {2^{c\times (l - min(l, min(\left \| \textbf{H} - x_{fp} \right \|)))}} ,}
	\label{eqn:inpast_traj}
\end{equation}
where $\textbf{H}$ denotes the list of odometry poses. 
The $\textbf{H}$ will be kept in the memory for 300.0~s (in our configuration) to prevent the list of odometry poses from getting too large and affecting the overall computation.
$c$ denotes the constant used to increase or reduce the weight of the past trajectory, which in our work is configured as $0.5$.
The weight of the past trajectory will be calculated in exponential form, whose value is affected by the distance of laser scan from the given frontier.
We aim to provide fast exploration for middle or small environment, and hence 300.0~s is sufficient in our use case. 
For larger environment, the number of history can be adjusted and the trajectory of neighboring AGV's pose can be stored in a more sparse array.
If the given frontier is located outside of the laser scan, then the output will be $1.0$, whereas the closer a given frontier to the trajectory, output of Equation~(\ref{eqn:inpast_traj}) will be closer to $0.0$.

Combining both Equations~(\ref{eqn:revenueFactor}) and (\ref{eqn:inpast_traj}), we can obtain the revised $k$ value:
\begin{equation}
	k = \frac{2^{c\times (l - min(l, min(\left \| \textbf{H} - x_{fp} \right \|)))}}{(h_{rad} \times \psi)},
	\label{eqn:combinedFactorInPast}
\end{equation}

By combining the weight of past trajectory $k$ into the cost function, we have modified the cost function to balance out frontier information gain and nearest frontier selection.
This becomes essential when integrated with the earlier partition-based frontier allocation, as it enables each AGV to effectively navigate its designated area.

\subsubsection{Attempt-Based Goal Assigner: }
Subsequently, we have also amended the goal-assigning function from highest revenue assignment to attempt-based goal assigner.
The primary objective is to encourage the AGV to actively explore other potential frontiers in the event that the current highest-revenue frontier fails to satisfy the assignment criteria (i.e. unreachable goal, stuck, and inaccurate frontier location).
In contrast to the original goal-assigning function from~\cite{Umari2017Autonomous}'s exploration strategy, the proposed goal-assigning function will assign multiple AGVs to the same goal if there exists a frontier with the highest revenue among all AGVs. 
It heavily relies on the cost function to mitigate this phenomenon, and it does not guarantee optimality. 
Thus, the attempt-based goal assignment will check the three conditions imposed before assigning, which ensures the goal assigned will not conflict with other AGVs.
The attempt-based goal assignment is shown in Algorithm~\ref{alg:goal_assign}. 
\begin{algorithm}[h]	
	\caption{Attempt-based Goal Assigning Function}
	\label{alg:goal_assign}
	\fontsize{8pt}{8pt}\selectfont
	\KwData{revenue\_list, $\textbf{R}$}
	\KwResult{\textit{goal\_assigned} $x_{gr}$}
	\BlankLine 
	\textbf{function} assign\_goal() \BlankLine \vspace{-0.11cm}
	1. Initialize variables \BlankLine \vspace{-0.11cm}
	attempt $= 0$, NotAssign $= false$ \BlankLine \vspace{-0.11cm}
	2. Perform goal assignment until a goal is assigned to AGV \BlankLine \vspace{-0.11cm}
	\While{NotAssign is $false$ \& attempt $<$ len($\textbf{R}$)}{
		2.1 $R_{\text{winner\_id}}$ = getMaxRevenueIndex($\textbf{R}$, attempt) \BlankLine \vspace{-0.11cm}
		2.2 Check whether $R_{\text{winner\_id}}$ is in invalid frontier list  \BlankLine \vspace{-0.11cm}
		2.3 Check whether $R_{\text{winner\_id}}$ is in other AGV's goal assigned history \BlankLine \vspace{-0.11cm}
		2.4 Check whether $R_{\text{winner\_id}}$ is in own goal assigned history \BlankLine \vspace{-0.11cm}
		2.5 Evaluate the conditions from 2.2 to 2.4 \BlankLine \vspace{-0.11cm}
		\If{all conditions not match}{
			$x_{gr}$ = $R_{\text{winner\_id}}$ \BlankLine \vspace{-0.11cm}
			Assign $R_{\text{winner\_id}}$ as the current goal \BlankLine \vspace{-0.11cm}
			publish $R_{\text{winner\_id}}$ to ``\textit{/shared\_goal}'' \BlankLine \vspace{-0.11cm}
			NotAssign $=false$ \BlankLine \vspace{-0.11cm}
		}
		\Else{
			attempt += 1 \BlankLine \vspace{-0.11cm}
		}
	}
	3.Return $x_{gr}$  \BlankLine \vspace{-0.11cm}
\end{algorithm}
The goal-assigning function will check for the validity of the highest revenue frontier against three criteria: (1) an invalid frontier list; (2) another AGV's goal history (converted using relative pose transformation); and (3) its own goal history.
Should any one of the conditions not be met, the iteration of assigning will continue until the next highest frontier becomes the new goal.

\subsubsection{Stuck Detection Module: }
Next, we will integrate the stuck detection module along with the proposed cost function and goal-assigning module. 
The main reason it is integrated into the assigner module is that we can monitor the time of exploration mission and subsequently determine whether an AGV is stuck (navigation stack error or no frontier in the partitioned zone for a certain time).
We monitor the time of last goal assigned $ t_{ge, x_{fp}}$ against the current time $t_{now}$ and last position $P_{now}$ against last reference pose $P_{ref}$ using the following equation:
\begin{equation}
	t_{stuck} = \left\{\begin{matrix}
		true & \text{if } (t_{ge, x_{fp}} - t_{now} < T_{\text{rec}}) \lor (\left \| P_{now} - P_{ref} \right \| < \epsilon \wedge t_{now} - t_{ref} \geq T_{\text{rec}}) \\ 
		false & \text{otherwise}
	\end{matrix}\right.
	\label{eqn:stuckCheckModule}
\end{equation}
where $T_{\text{rec}}$ denotes the time threshold for determining whether an AGV is stuck. 
$P_{now}$ is the current pose of the AGV and $P_{ref}$ is the reference pose of an AGV taken at time reference $t_{ref}$ that is periodically updated when AGV is confirm moving.
Meanwhile, $\epsilon$ refers to the distance threshold, which an AGV is considered stationary (recommended distance for simulation and experiment: 0.10~m).
Meanwhile, $T_{\text{rec}}$ is predefined as a ROS parameter during the initialization process and can normally be treated as a buffer time after an AGV is assigned a frontier.
Normally, $T_{\text{rec}}$ is set to a value greater than $10.0$~s so that the stuck detection module is not triggered too easily and also avoiding an excessively long recovery process.
Thus, the ideal range proposed in this paper is $T_{\text{rec}} \in \{10.0,...,120.0\}$ seconds. 
This range reflects a trade-off that is observed empirically, which values below 10.0~s risk false-positive stuck detections during normal navigation delays (for instance, waiting for the local planner to re-plan around an obstacle) whereas values above 120~s introduce unnecessarily delay recovery once an AGV genuinely has no reachable frontier left in its partition.

By combining the proposed cost function, stuck detection module, and attempt-based goal assigner, we can obtain the revised distributed goal assigning with stuck detection in Algorithm~\ref{alg:dist_Assigner}.
\begin{algorithm}[h]	
	\caption{Distributed Goal Assigning Algorithm}
	\label{alg:dist_Assigner}
	\fontsize{8pt}{8pt}\selectfont
	\KwData{\textit{centroids }$x_{fp}$, \text{AGV's trajectory }$\textbf{H}_{q}$, \textit{/shared\_goal} $\textbf{x}_{G_{\{1,...,n\}}}$}
	\BlankLine 
	\textbf{function} DistributedAssigner() \BlankLine \vspace{-0.11cm}
	1. Initialize variables \BlankLine \vspace{-0.11cm}
	2. Transform \textit{/shared\_trajectory }$\textbf{H}_{q}$ and \textit{/shared\_goal}, $\textbf{x}_{G_{\{1,...,n\}}}$ using Eqn.~\ref{eqn:relativePoseTransform} \BlankLine \vspace{-0.11cm}
	3. Perform tracking if the ROS node is active:\BlankLine \vspace{-0.11cm}
	\While{ROS not shut\_down}{
		3.1 Check available AGV in the ROS network \BlankLine \vspace{-0.11cm} 
		3.2 Check whether the AGV is stuck using Eqn.~\ref{eqn:stuckCheckModule} \BlankLine \vspace{-0.11cm} 
		\If{AGV is not stuck}{
			3.2.1 Perform revenue calculation using Eqn.~\ref{eqn:revenue_function} \BlankLine \vspace{-0.11cm} 
			3.2.2 Check whether AGV can be interrupted \BlankLine \vspace{-0.11cm} 
			\If{AGV can be interrupted}{
				Attempt to assign goal using Algorithm~\ref{alg:goal_assign}\BlankLine \vspace{-0.11cm} 
			}
			\Else{
				Display exploration status \BlankLine \vspace{-0.11cm} 
			}
		}
		\Else{
			Publish stuck signal to distrbuted frontier filtering module  \BlankLine \vspace{-0.11cm} 
		}
	}
\end{algorithm}
Leveraging Algorithm~\ref{alg:dist_Assigner}, an AGV can assign goals based on the ideal revenue frontier without conflicting with other AGVs in the fleet. 
Provided there is a connection among the fleet, an AGV can exchange goal history utilizing relative pose transformation and avoid assigning the same goal.

\section{Simulation}
\label{sec:simulation}
\begin{figure}[h]
	\centering
	\vspace{-0.1cm}
	\includegraphics[width=0.78\textwidth]{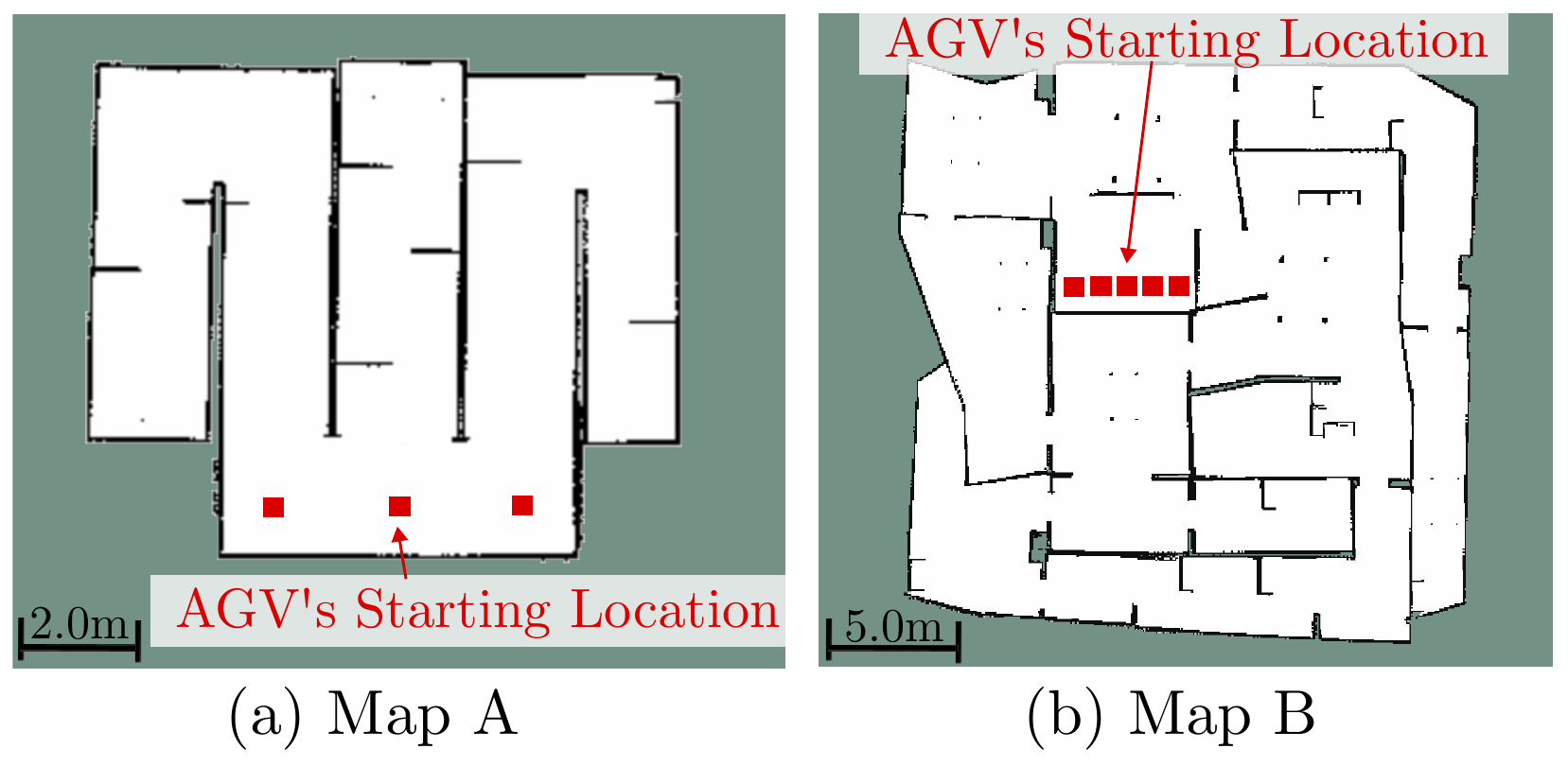} 
	\vspace{-0.2cm}
	\caption{Two maps selected for simulation. Map A is a simple three-pathway map with a surface area of $120.0m^2$, used for the three AGVs' simulations, whereas Map B is a more complex map with a surface area of $442.0m^2$, used for the two to five AGVs' simulations. The location for Map B starts with 2 AGVs are placed at far end of each side (left and right), and slowly populated to the middle when the number of AGVs is 5.}
	\label{fig:SimulationMap}
	\vspace{-0.46cm}
\end{figure}

Before deploying to the real-world scenario, we conduct a few simulations to evaluate performance of the revised cost function and DCTM-RRT exploration strategy. 
The workstation used for simulation is equipped with Ubuntu 18.04 and ROS Melodic, where its specifications are shown as follows: Core-i9 10900k, 64GB RAM, and Nvidia RTX A6000.
The AGV simulated in the Gazebo environment is Turtlebot3 Waffle Pi with Gmapping~\cite{Abdelrasoul2016quantitative} for RRT~\cite{Umari2017Autonomous}, MEF-Explore~\cite{pongsirijinda2025mef}, and proposed DCTM-RRT, Modified Cartographer~\cite{Yu2021Smmr} for SMMR~\cite{Yu2021Smmr}, and TEB planner~\cite{Roesmann2017Kinodynamic} for all navigation stack.
The exploration maps utilized for the simulation are depicted in Fig.~\ref{fig:SimulationMap} and map-merging~\cite{horner2016map} is exclusively employed for visualization (RVIZ) purposes of the explored area, without being involved in any aspect of the exploration process.
Certain parameters that were not examined are presented with a reference value as indicated in Table~\ref{tbl:variable}. 
Most of the non-critical parameters are systematically tested and selected based on heuristic judgment.
It is important to note that the modified cartographer from~\cite{Yu2021Smmr} includes a built-in cartographer for merging the submaps generated by each AGV.
During the simulation phase, we investigate three critical factors pertaining to the DCTM-RRT exploration strategy: benchmarking revenue calculation against existing methods, data transmission during exploration, and benchmarking for comprehensive exploration.

\subsection{Study of Different Revenue Calculation}
\label{subsec:parameterStudy}
In this subsection, we study the difference between original cost functions and how it affects the exploration based on the revenue output generated from the distributed assigner module.
Here, we compare the 3 different approaches of revenue function, namely (1) nearest distance revenue, (2) original cost function, and (3) improved cost function with $\psi=\{1.50, 1.75, ... , 2.50\}$.

\begin{figure}[H]
	\centering
	\begin{subfigure}{0.75\textwidth}
		\includegraphics[width=\textwidth]{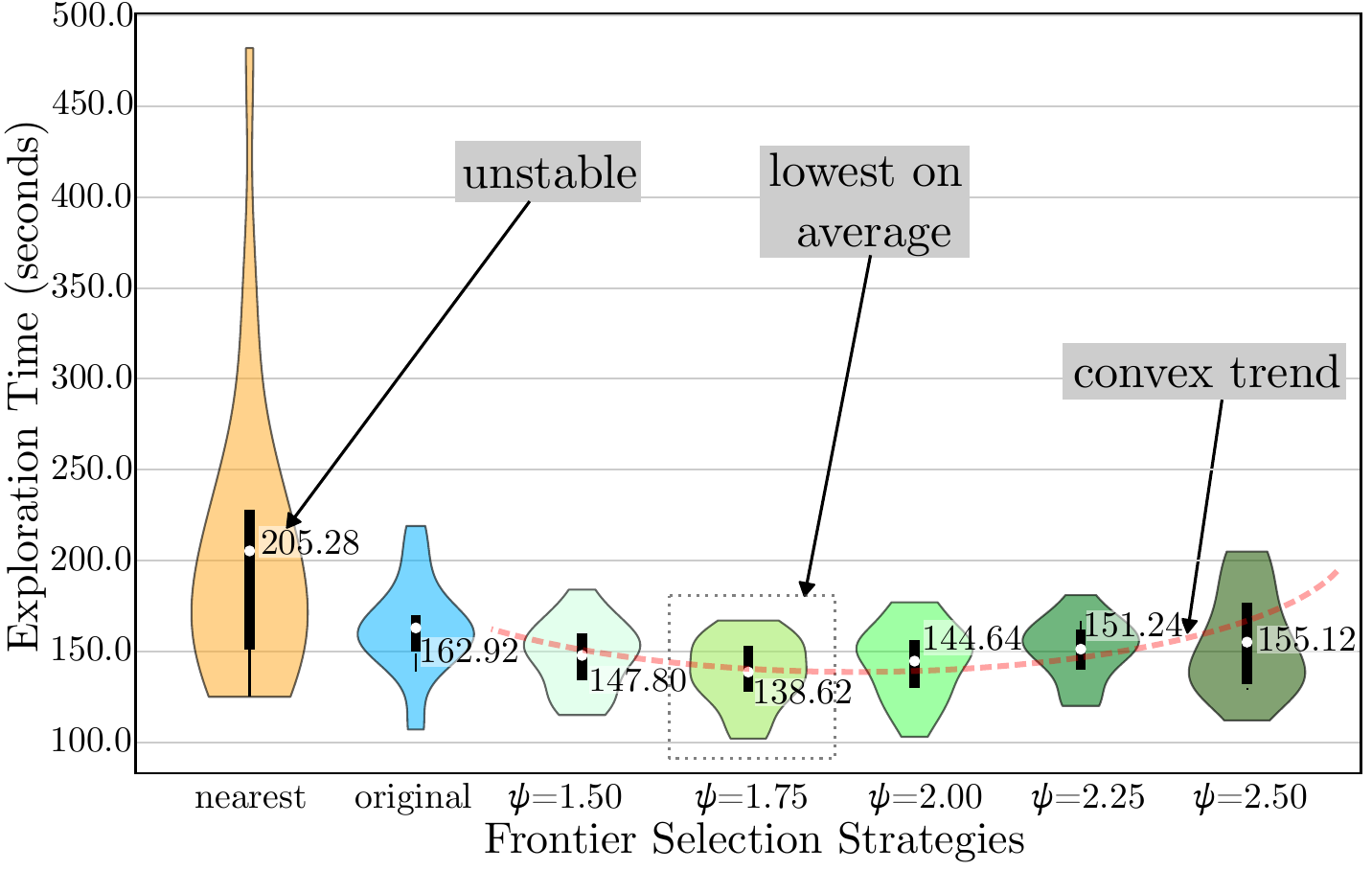}
		\caption{Average exploration time against various revenue functions}
		\label{fig:Sim1_time}
	\end{subfigure}
	\vspace{-0.16cm}
	\begin{subfigure}{0.75\textwidth}
		\includegraphics[width=\textwidth]{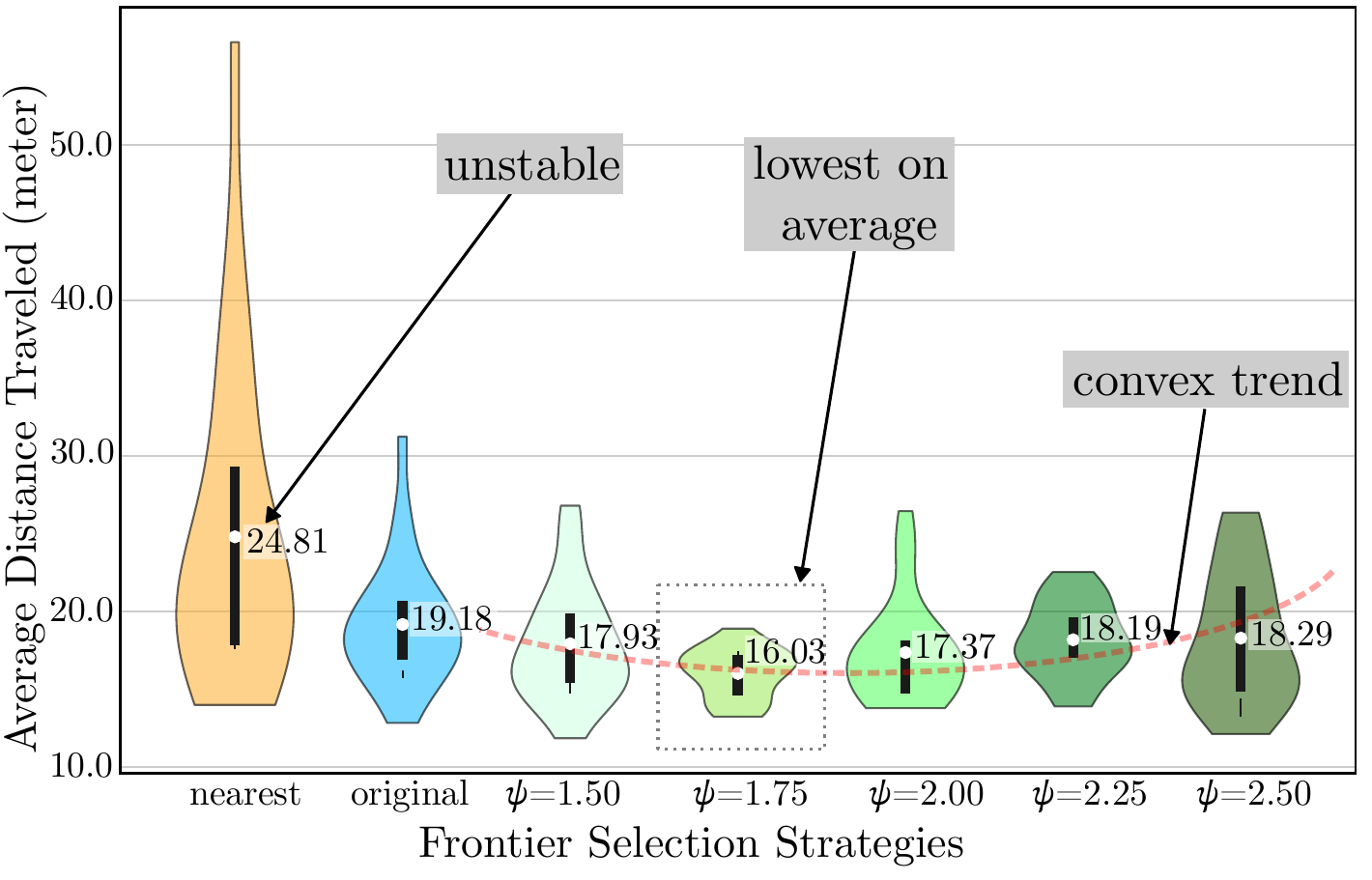}
		\caption{Average distance traveled against various revenue functions}
		\label{fig:Sim1_dist}
	\end{subfigure}
\caption{Violin plots showing exploration time (top) and average distance traveled (bottom) for 3
		AGVs in Map A across 25 runs per configuration. Orange: nearest distance strategy; Blue: original cost
		function; Green hues: DCTM-RRT with  $\psi \in \{1.50,1.75,...,2.50\}$.}
	\label{fig:Sim1_result}
	\vspace{-0.26cm}
\end{figure}

To compute the revenue using only the nearest distance, we formulate the nearest distance revenue function as follows:
\begin{equation}
	R\left(x_{f p}\right) = min(d(x_{r},x_{fp}), \beta) -  \beta,
	\label{eqn:nearestDistCost}
\end{equation}
where $\beta$ is the distance threshold to determine maximum revenue for the given frontier $x_{fp}$.
In essence, the closer frontier will have a higher revenue, meaning that the nearest frontier will be covered first compared to more distant frontiers.

After that, we performed a simulation with three AGVs to study the differences in frontier selection strategies against exploration time and distance traveled.
The simulation for each of the different parameter configurations is executed 25 times, resulting in 175 simulation runs in total.
The result of the simulation is shown in Fig.~\ref{fig:Sim1_result}.
Based on the observation, the nearest frontier strategy has the worst exploration time, averaging 205.28~s, and travels a longer distance compared to other strategies.
The main reason is that the AGVs tend to be stuck at the nearest frontier and susceptible to noise. 
By introducing a different revenue calculation, the exploration time can be reduced and stabilized. 
Meanwhile, this trend also applied to the average distance traveled. 
By further studying the parameter $\psi$, we observed that when the value is equivalent to 1.75, it managed to explore faster and covered less distance. 
Note that even when another non-optimal $\psi$ value is chosen, it tends to outperform the original revenue calculation function.
It seems like both the average distance traveled and exploration time for $\psi$ resemble a convex-like pattern. 
A further investigation can be conducted in the future to study its correlation with the hysteresis radius. 

\vspace{-0.2cm}

\subsection{Exploration's Data Transmission Study}
\label{subsec:dataTrans}

\begin{table}[h]
	\centering \footnotesize
	\caption{One hundred and twenty seconds of Data Transmission between Different Exploration Strategies Started at 30.0~s and Terminated at 150.0~s.}
	\begin{tabular}{@{}l|r|c@{}}
		\toprule
		Exploration strategies & \begin{tabular}[c]{@{}c@{}}Average data \\ transmitted per AGV \end{tabular}& \begin{tabular}[c]{@{}c@{}}Average map \\ coverage \\at 150.0~s \end{tabular} \\ \hline \hline
		RRT  & 2899.30 $\pm$ 54.02 KB & 38.80\% \\
		SMMR & 3780.55 $\pm$245.42 KB & 41.79\% \\
		\rowcolor[HTML]{9AFF99} DCTM-RRT (Proposed) & \textbf{151.67 $\pm$ 13.96} KB & \textbf{54.62\%} \\ \bottomrule
	\end{tabular}
	\label{tbl:dataTransmission}
	\vspace{-0.1cm}
\end{table}

In this simulation, we will examine the data transmission between the proposed DCTM-RRT and exploration strategies such as RRT~\cite{Umari2017Autonomous} and SMMR~\cite{Yu2021Smmr}.
To ensure unbiased data transmission among the AGVs during exploration, we limit the exploration duration to 120.0~s, following an initial exploration period of 30.0~s, and concluding at 150.0~s.
Each exploration strategy is allocated a buffer of 30.0~s to initialize the AGVs while waiting for data transmission to be established among neighboring AGVs.
We consider this a fair comparison, as the exploration time and the amount of data transferred vary from one strategy to another, resulting in differing times required to fully explore a map.
This leads to additional communication overhead when compared to other strategies that have completed exploration significantly earlier.
Therefore, we focus on a segment of the exploration process to analyze the communication between AGVs.

We use Map B shown in Fig.~\ref{fig:ExperimentMap} for simulation, in which 5 Turtlebot3 are deployed to study the data transmitted.
To maintain equity among the strategies, we adhered to the same frequency configurations as outlined in the works of \cite{Umari2017Autonomous}'s and \cite{Yu2021Smmr}'s work.
The proposed DCTM-RRT operates at 50.0~Hz for local RRT frontier detection and 10.0~Hz for global detection. The frontier filtering module functions at an operating frequency of 20.0~Hz, while the goal assigner module runs at 5.0~Hz. 
Subsequently, we will examine the data transmission methodology for RRT and SMMR. 
In the case of RRT, communication occurs solely from a central server to each individual AGV, with no inter-AGV communication taking place. 
The topics that are monitored in RRT include ``\textit{/AGV/Map}'' and ``\textit{/AGV/movebase\_node/global\_costmap/costmap}''.
Therefore, the communication captured for RRT is exclusively between individual AGVs and centralized servers.
Conversely, SMMR depends on inter-AGV communication to facilitate the exchange of submaps, thereby enhancing the generation of optimal exploration frontiers. The concept of exchanging individual sub-maps ``\textit{/AGV/Map}'' from Cartographer has led to a significant increase in the communication data rate as the number of AGV fleets has grown.

The simulation is carried out in 10 iterations for each exploration strategy (30 simulations in total), of which 120.0~s of topics utilized are recorded as rosbag and study the data transmitted.
In RRT, we only consider the transmitted data to centralised server, while the SMMR is transmitting its submaps to the neighboring AGV.
The proposed DCTM-RRT transmitted data will be solely based on the three common topics from ``\textit{/detected\_points}'', ``\textit{/shared\_position}'', ``\textit{/shared\_goals}'' shared among the neighboring AGVs.
Subsequently, the map coverage of the explored region at the terminated time (150.0~s) is analyzed to study the efficiency of each exploration strategy.
The result of this simulation is shown in Table~\ref{tbl:dataTransmission}.

As observed from the result, proposed DCTM-RRT exploration strategy has the least data transmitted during exploration phase when compared to RRT ($\times$19.12) and SMMR ($\times$24.93).
Although RRT does not transmit data between each AGV due to its centralised architecture, each AGV has to communicate with the centralised server to assign goal.
This can potentially become a single point of failure if there is communication hiccups.
Meanwhile, SMMR using cartographer has the most data transmitted for submaps only, when compared to RRT, which only uses global costmap and local maps with centralised server.
When it comes to the map coverage at the termination time, RRT has the least coverage when compared to SMMR and proposed DCTM-RRT. 
The underlying cause is the inherently random selection of frontiers by RRT, which can sometimes lead to a less than optimal choice for exploration.
The SMMR although is very efficient at generating a good map representation using modified Cartographer for most of the time, we notice it is quite slow to start and multiple robots starting at same location has somehow restricted its performance.
Nevertheless, the proposed DCTM-RRT exploration strategy has performed exceptionally for map coverage at 150.0~s. 
Next, we will further study the full exploration duration and traveled distance for all three exploration strategies.

\vspace{-0.4cm}

\subsection{Benchmark and Comparison of Exploration Strategies}
\label{subsec:benchmark}

\begin{figure}[htbp]
	\centering
	\begin{subfigure}{0.85\textwidth}    
		\includegraphics[width=\textwidth]{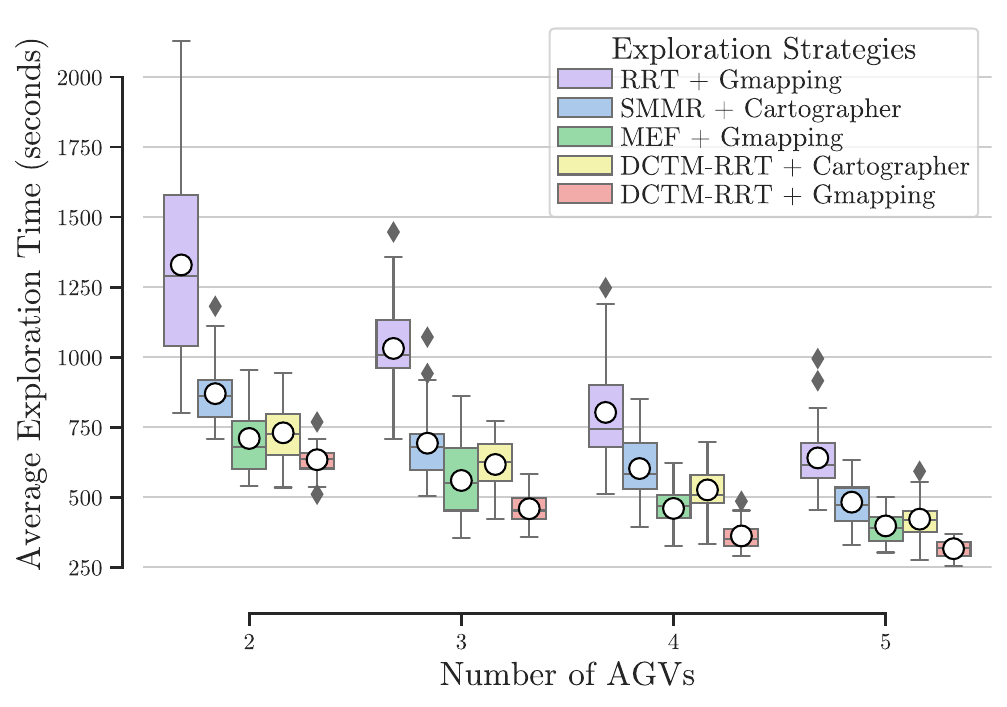}
		\caption{Study of exploration time against different exploration strategies}
		\label{fig:Sim2_time}
	\end{subfigure}
	\vspace{-0.16cm}
	\begin{subfigure}{0.85\textwidth}    
		\includegraphics[width=\textwidth]{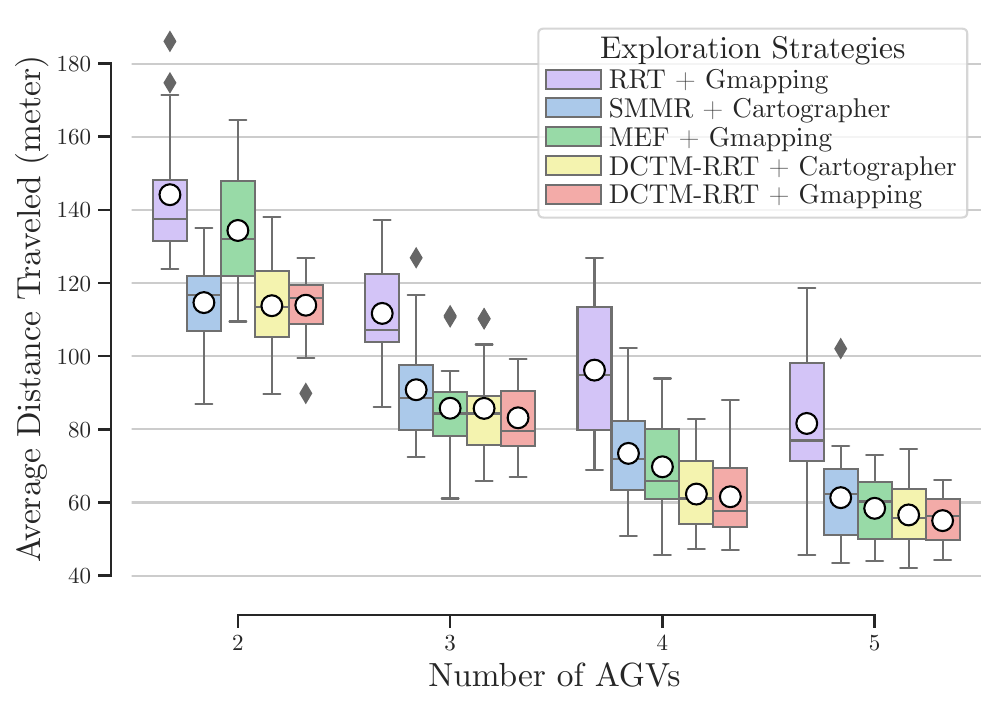}
		\caption{Study of distance traveled against different exploration strategies}
		\label{fig:Sim2_dist}
	\end{subfigure}        
	\caption{Benchmarking of different exploration strategies (RRT, SMMR, MEF-Explore [Gmapping], and proposed DCTM-RRT [Cartographer and Gmapping]) with number of AGVs in Map B. Note that the line in bar plot denotes median of simulation, where the white dot represents the mean of each strategy.}
	\label{fig:Sim2_result}
	\vspace{-0.26cm}
\end{figure}

Using the exact optimal parameter, $\psi$ obtained from the previous subsection, we now perform benchmarking of the proposed DCTM-RRT against existing methods such as RRT~\cite{Umari2017Autonomous} and SMMR~\cite{Yu2021Smmr} exploration strategies, as well as the recent communication-constrained entropy-field-based exploration, MEF-Explore~\cite{pongsirijinda2025mef}.
Note that RRT exploration remained a centralized approach, while SMMR, MEF-Explore, and the proposed DCTM-RRT are distributed.
DCTM-RRT are studied in two different SLAM methods, which are Gmapping and modified cartographer from~\cite{Yu2021Smmr}, while MEF-Explore is paired with Gmapping and denoted as MEF + Gmapping.
Each exploration strategy will be simulated for 25 times and the number of AGVs used in the simulation ranged from 2 to 5, resulting in a total of 500 completed simulations.
Runs in which the AGVs became stuck are excluded from the exploration time and distance results.
Instead, they are reflected in the success rate (Table~\ref{tbl:successRate}).
The benchmarking simulation is carried out in Map B, as shown in Fig.~\ref{fig:SimulationMap}, and all the initial locations of the AGVs are further away from each other. 
The results of exploration strategies' benchmarking can be shown in the Fig.~\ref{fig:Sim2_result}.


As observed in Fig.~\ref{fig:Sim2_time}, the DCTM-RRT exploration strategy, which employs two distinct SLAM methods (Gmapping or Cartographer), surpasses both RRT and SMMR exploration strategies across various AGV ranges in terms of average exploration time and distance covered.
However, not all of these differences are statistically significant, particularly the distance compared with SMMR, which will be discussed later in this subsection.
Overall, a downward trend is evident for all exploration strategies regarding traveled distance and exploration time as the number of AGVs increases.
However, when the number of AGVs reaches 5, the differences among these strategies in terms of distance traveled and exploration time become less pronounced.
We believe that as the number of robots increases, the benefits of different strategies diminish due to the saturation of robots for effectively exploring an unknown environment.
It is noted that the DCTM-RRT exploration strategy demonstrates greater consistency in exploration time with fewer fluctuations in the collected data, whereas the RRT exploration strategy tends to be more sparse.
The variation in exploration times ranges from 209.61\% (RRT compared to DCTM-RRT + Gmapping) and 137.19\% (SMMR compared to DCTM-RRT + Gmapping) for 2 AGVs, escalating to 202.30\% (RRT vs. DCTM-RRT + Gmapping) and 152.41\% (SMMR vs. DCTM-RRT + Gmapping) for 5 AGVs.
In contrast, utilizing cartographer with DCTM-RRT results in an average slowdown in exploration time of 32.06\% (15.15\% for 2 AGVs, 34.36\% for 3 AGVs, 45.38\% for 4 AGVs, and 33.34\% for 5 AGVs) and a similar reduction in traveling distance of 1.96\% (1.01\% for 2 AGVs, 3.09\% for 3 AGVs, 1.02\% for 4 AGVs, and 2.82\% for 5 AGVs).
We observe that the time difference between SMMR and DCTM-RRT increases as the number of AGVs rises.
Meanwhile, the distance traveled by DCTM-RRT using various SLAM methods shows minimal variation, only differing by 1.96\%.
Regarding average distance traveled, SMMR occasionally outperforms DCTM-RRT exploration, but only when there are 2 AGVs.
Nonetheless, as the number of AGVs increases from 3 to 5, SMMR achieves a greater average traveled distance compared to our proposed method (90.8~m vs. 83.2~m and 61.3~m vs. 55.0~m).
The primary reason is that the partition algorithm in our proposed method enables the AGVs to navigate within the specified area, while the SMMR occasionally permits several AGVs to investigate the same area when the number of frontiers decreases.
We note that the modified cartographer does not outperform Gmapping during exploration, which can be attributed to the different modules that have been implemented.
It is important to mention that in terms of the quality of the generated map, the cartographer remains significantly superior to Gmapping.
Modules such as map-merging and the conversion of the probabilistic map to a discrete map require more computational resources, resulting in slower generation of the merged map for frontier creation.
Nevertheless, the modified cartographer offers the advantage of enabling occupancy grid sharing among multiple robots on a small scale.
At the same time, the RRT exploration does not yield consistent results across most simulations due to its inherent randomness, often leading to the exploration of the same area.

In comparison with MEF + Gmapping~\cite{pongsirijinda2025mef}, the proposed DCTM-RRT + Gmapping achieves both a shorter average exploration time and a shorter average traveled distance across all fleet sizes.
MEF + Gmapping requires 11.95\%, 21.93\%, 27.12\%, and 25.66\% more exploration time than DCTM-RRT + Gmapping with 2 to 5 AGVs (710.1~s vs 634.3~s, 560.2~s vs 459.4~s, 460.4~s vs 362.2~s, and 398.0~s vs 316.7~s, respectively), and it travels 17.94\%, 3.14\%, 13.30\%, and 6.11\% further.
Nevertheless, MEF + Gmapping explores faster than both RRT and SMMR across all fleet sizes, reducing the exploration time by 17.55\% to 23.62\% compared to SMMR.
It is also slightly faster than DCTM-RRT + Cartographer (e.g., 710.1s vs 730.4s with 2 AGVs and 398.0s vs 422.0s with 5 AGVs).
However, with 2 AGVs, its average traveled distance (134.4~m) is the second highest among all strategies after RRT (144.2~m), even though its exploration time is shorter than both SMMR and RRT.
Based on our observation of the simulations, several factors contribute to this behavior.
First, with 2 AGVs, both AGVs are frequently directed toward the same goal for approximately half of the exploration and only diverge after roughly 60\% of the exploration, which leads to repeated traversal of the same regions.
Second, the entropy-field formulation discourages overlap but does not ensure distinct goals across the fleet~\cite{pongsirijinda2025mef}.
As a result, several AGVs tend to move toward the same goal, which causes congestion even when alternative frontiers are available.
Third, although the goal assigner combines distance and frontier cluster information to select a feasible goal, its performance decreases when only a few frontiers remain.
In this case, an AGV may select a more distant goal instead of a closer one, which reduces its traveling efficiency.
Lastly, without a goal validation mechanism, a goal may be placed inside an obstacle.
In comparison, DCTM-RRT assigns each AGV to its own partition, and its stuck detection module enables the AGV to recover from unreachable goals.

To verify that these differences do not result from run-to-run variation, we conducted statistical significance testing across 25 simulations for each strategy and fleet size.
We employed Welch's $t$-test with Holm–Bonferroni correction applied to 36 pairwise comparisons of each metric, the Mann–Whitney $U$ test as a non-parametric validation, and Hedges' $g$ to quantify effect size (comprehensive results are available in the supplementary statistical analysis).
Regarding exploration time, DCTM-RRT + Gmapping demonstrates significantly superior speed compared to RRT, SMMR, and MEF + Gmapping across all fleet sizes (adjusted $p<0.05$, mostly $p<0.001$), with substantial effect sizes ($g$ ranging $-0.81$ to $-4.03$).
DCTM-RRT + Cartographer exhibits significantly faster performance than RRT at all fleet sizes.
However, its superiority over SMMR achieves statistical significance only with 2 AGVs (adjusted $p=0.001$).
As for 3 to 5 AGVs, its moderate effect ($g=-0.65$ to $-0.74$) does not withstand the correction (adjusted $p=0.065$ to $0.101$).
MEF + Gmapping demonstrates substantially superior speed performance compared to both RRT and SMMR across all fleet sizes (adjusted $p\leq0.011$), with the only significant performance differential from DCTM-RRT + Cartographer occurring at 4 AGVs.
Regarding traversed distance, both DCTM-RRT configurations achieve significantly reduced travel distances relative to RRT at all fleet sizes (adjusted $p<0.001$).
However, their advantage over SMMR reaches statistical significance only with 4 AGVs (adjusted $p=0.028$ to $0.039$).
Conversely, MEF + Gmapping requires significantly greater travel distance than both DCTM-RRT configurations and SMMR only when operating with 2 AGVs (adjusted $p\leq0.001$), which aligns with the overlapping goal assignment patterns documented previously.
Finally, the two SLAM methodologies employed within DCTM-RRT exhibit significant differences in exploration duration (adjusted $p\leq0.005$) but show no significant difference in traveled distance (adjusted $p=1.000$).
This suggests that the SLAM methodology primarily influences exploration velocity rather than the individual distance traversed by each AGV.
The detailed statistical analysis is included in Appendix~A.

To better evaluate the performance of the existing exploration strategy, we introduce another metric: success rate based on the exploration, which can be denoted as follows:
\begin{equation}
	S_{r} = \frac{\text{\textit{number of successful exploration}}}{\text{\textit{total number of simulation}}}
\end{equation}
where it considers the total number of successful explorations and the chances that exploration failed to be carried out. 
The definition of unsuccessful exploration often refers to the AGV being stuck or unable to complete exploration after certain time.
It occurs when the AGV stops exploration for at least 300~s (not moving due to goal inside wall or no new waypoint assigned) after 50\% of the map being explored.
Table~\ref{tbl:successRate} shows the success rate of the simulation. 

\begin{table}[h]
	\caption{Success rate, $S_{r}$ of different exploration strategies in percentage.}
	\vspace{-0.3cm}
	\centering \footnotesize
	\begin{tabular}{@{}l|cccc@{}}
		\cmidrule(l){2-5}
		& \multicolumn{4}{c}{Number of AGVs} \\ \midrule
		Exploration strategies & \multicolumn{1}{c}{2} & \multicolumn{1}{c}{3} & \multicolumn{1}{c}{4} & \multicolumn{1}{c}{5}   \\ \hline \hline
		RRT& 84\% & 75\% & 68\% & 52\%     \\
		SMMR&    100\%     &    100\%     & 96\% & 88\%  \\
		MEF + Gmapping&    100\%     &    100\%     & 96\% & 88\%  \\
		{\begin{tabular}[c]{@{}c@{}}DCTM-RRT + Cartographer \\ (Proposed)\end{tabular}}&    100\%     &    100\%     & 96\% & 84\%  \\
		\rowcolor[HTML]{9AFF99} {\begin{tabular}[c]{@{}c@{}}DCTM-RRT + Gmapping \\ (Proposed)\end{tabular}} &     \textbf{100\%}    &     \textbf{100\%  }  &  \textbf{  100\% }    &   \textbf{100\% }   \\ \bottomrule
	\end{tabular}
	\label{tbl:successRate}
	\vspace{-0.3cm}
\end{table}

As shown in Table~\ref{tbl:successRate}, we observe that the success rate of DCTM-RRT using gmapping exploration strategy outperforms RRT, SMMR, and MEF + Gmapping exploration.
The RRT exploration often gets stuck when the frontier is assigned to an obstacle (a wall) and is unable to recover from it.
Meanwhile, MEF + Gmapping achieves the same success rate as SMMR, with failures occurring with 4 and 5 AGVs.
These failures are mainly caused by AGVs becoming stuck after a goal is assigned inside an obstacle (a wall), because the goal state (open area or obstacle) is not checked against the map.
MEF + Gmapping is also affected by congestion when multiple AGVs move toward the same goal during the final phase of exploration, which can leave a few AGVs stuck in a narrow corridor.
Meanwhile, the modified version of Cartographer used in SMMR occasionally has issues that cause the exploration to break.
Even with the stuck detection module, DCTM-RRT + Cartographer can only mitigate certain stuck situations, and some situations remain unrecoverable.
This suggests that the modified Cartographer implementation encounters a computational bottleneck as the number of AGVs increases.

\subsection{Ablation Study of DCTM-RRT Exploration Modules}
\label{subsec:ablation}
In order to further delineate the specific contributions of the two primary modules introduced in Section~\ref{sec:DCTMRRT}, namely the distributed goal assigner and the stuck detection module, we have performed an additional ablation study based on the complete DCTM-RRT method.
In this subsection, we compare three configurations: (1) \textbf{A + B}, which represents the full proposed method with both the stuck detection (A) and the proposed assigner (B) activated; (2) \textbf{A}, in which the proposed assigner is substituted with a baseline assignment strategy while the stuck detection remains operational; and (3) \textbf{B}, where only the new assigner is utilized while the stuck detection module is turned off.
The configurations are listed in the same order in Table~\ref{tbl:ablation} and in the following discussion.
The study is conducted in Map B with a fleet of 5 AGVs, and each configuration is executed 25 times independently, culminating in a total of 75 simulation runs. 
The outcomes of the simulations for the different modules are summarized in Table~\ref{tbl:ablation}.

\begin{table}[h]
	\centering \footnotesize
	\caption{Ablation study of the stuck-detection (A) and distributed goal assigner (B) modules, 5-AGV fleet, 25 runs per configuration.}
	\begin{tabular}{@{}l|cc|cc|cc|c@{}}
		\toprule
		Configuration & \begin{tabular}[c]{@{}c@{}}Mean\\ time (s)\end{tabular} & \begin{tabular}[c]{@{}c@{}}Time\\ SD\end{tabular} & \begin{tabular}[c]{@{}c@{}}Mean\\ Dist. (m)\end{tabular} & \begin{tabular}[c]{@{}c@{}}Dist.\\ SD\end{tabular} & \begin{tabular}[c]{@{}c@{}}Time $\Delta$\\ vs A+B\end{tabular} & \begin{tabular}[c]{@{}c@{}}Dist. $\Delta$\\ vs A+B\end{tabular} & \begin{tabular}[c]{@{}c@{}}Success\\ Rate\end{tabular} \\ \hline \hline
		\rowcolor[HTML]{9AFF99} A + B (Proposed) & \textbf{316.72} & 28.34 & \textbf{55.04} & 6.50 & -- & -- & \textbf{100\%} \\
		A (original assigner with stuck detection) & 346.84 & 46.70 & 61.85 & 8.91 & +9.51\% & +12.36\% & 100\% \\
		B (proposed assigner without stuck detection) & 317.83 & 26.61 & 59.65 & 8.37 & +0.35\% & +8.37\% & 96\% \\ \bottomrule
	\end{tabular}
	\label{tbl:ablation}
	\vspace{-0.1cm}
\end{table}

It should be noted that in configuration B (without the stuck detection module), autonomous guided vehicles became permanently immobilized and failed to complete the exploration phase in simulation run 14 (duration $\ge$ 900~s). 
Consequently, statistical analysis was performed on 24 successfully completed runs. 
The comprehensive method (A + B) demonstrates superior performance in terms of efficiency, attaining the minimum mean exploration duration (316.72~s) and minimum mean distance covered (55.04~m) among the three configurations examined. 
This finding indicates that the assignment module and stuck-detection module function in a complementary capacity rather than as redundant components. 
The implementation of the original assignment module paired with the stuck-detection module produced the poorest efficiency metrics, with mean exploration time increasing by 9.51\% and mean distance traveled increasing by 12.36\% relative to the full method. 
Furthermore, the original assignment module in configuration A exhibited the highest variability 
in exploration time (standard deviation of 46.70), demonstrating less predictable behavior in the original assignment approach. 
Nevertheless, the incorporation of the stuck-detection module mitigated potential immobilization events among the autonomous guided vehicles, resulting in a 100\% success rate. 
Conversely, the exclusion of the stuck-detection module (configuration B) primarily compromises robustness, while its effect on efficiency is smaller.
Although the exploration duration remains relatively comparable (difference of +0.35\%), the mean distance traveled is 8.37\% greater.
The primary observation indicates that autonomous guided vehicles demonstrate a propensity to become immobilized upon completing exploration of a designated region that lacks an unassigned frontier (as such areas are allocated to other agents through partitioning methodology). 
A noteworthy finding is that one instance among the 25 experimental runs failed to achieve complete exploration.
Collectively, these findings demonstrate that the two distinct modules effectively mitigate different categories of failure scenarios. 
In conclusion, the proposed goal-assigner module predominantly influences exploration efficiency (the temporal and spatial resources expended to attain comprehensive coverage), whereas the stuck-detection module predominantly influences mission reliability (the probability of successful mission completion). 
The combined A+B configuration alone achieves both the minimum average operational cost and a 100\% successful completion rate throughout all 25 experimental runs, thereby validating the architectural decision to incorporate both modules within the proposed methodology. 
The relative pose transformation and Voronoi-based frontier partitioning constitute integral structural elements of the distributed architecture and consequently remain constant across all three tested configurations, rather than functioning as independently removable components.


\section{Experimental Results}
\label{sec:deploymnet}
\vspace{-0.07cm}
In this section, we present the experimental result of exploration strategy in a real-world environment. 
Since it is known that the original RRT algorithm~\cite{Umari2017Autonomous} is slower than SMMR~\cite{Yu2021Smmr} in every aspect, we are going to only compare our proposed method, DCTM-RRT, against the SMMR algorithm.
This section can be divided into the following sections, which are experimental setup and results.

\subsection{Experimental Setup and Configurations}
\begin{figure*}[h]
	\centering
	\begin{subfigure}[t]{0.33\textwidth}    
		\vspace{-0.1cm}
		\includegraphics[width=\textwidth]{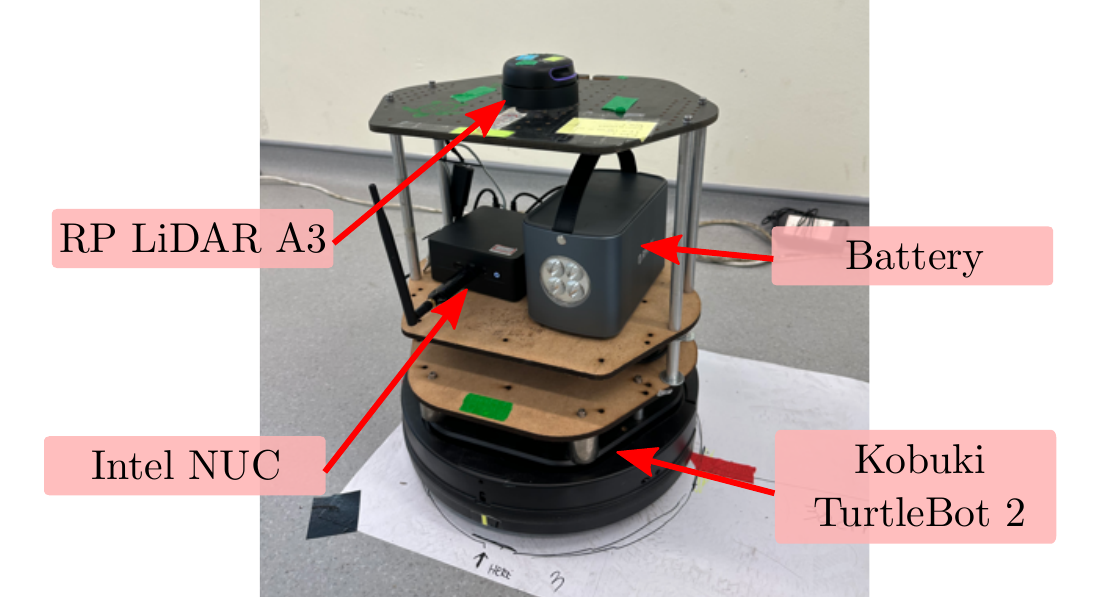} 
		\vspace{-0.5cm}
		\caption{The experimental AGV setup, which consists of an AGV base, sensors, computer unit, and battery.}
		\label{fig:Robot_Spec}
	\end{subfigure}
	\hspace{-0.5cm}
	\qquad
	\begin{subfigure}[t]{0.25\textwidth}    
		\vspace{-0.1cm}
		\includegraphics[width=\textwidth]{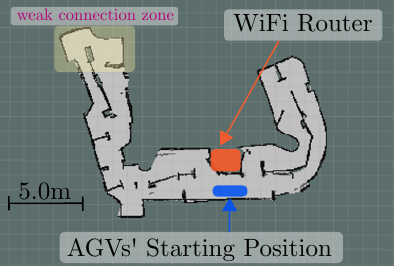}
		\vspace{-0.5cm}
		\caption{The experimental setup for comparing the  exploration strategies. The total area to explore is roughly 114.0m$^2$.}
		\label{fig:ExperimentMap}
	\end{subfigure}        
	\hspace{-0.5cm}
	\qquad	
	\begin{subfigure}[t]{0.35\textwidth}    
		\vspace{-0.1cm}
		\includegraphics[width=\textwidth]{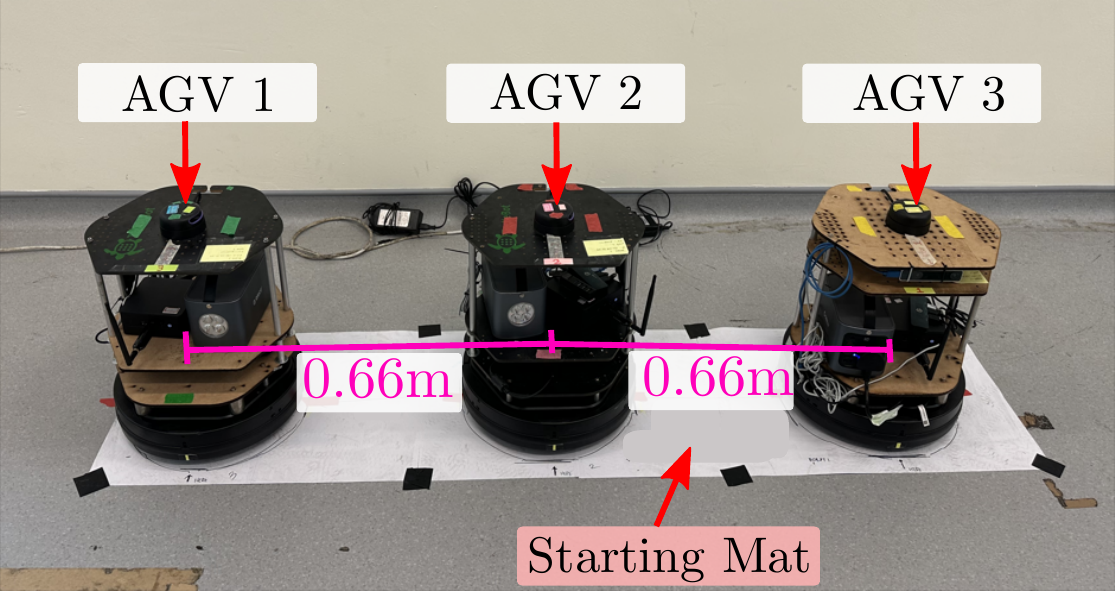}
		\vspace{-0.5cm}
		\caption{The initialization of the 3 Kobuki TurtleBots using a starting mat, which helps to identify relative position between each AGV in the fleet.}
		\label{fig:RobotSetup}
	\end{subfigure}        
	
	\vspace{-0.15cm}
	\caption{The hardware setup of the experiment, which consists of AGV base, sensors, computing module, environments, as well as initialization process during exploration.}
	\label{fig:experimentalSetup}
\end{figure*}

In this subsection, we will discuss the setup used for the experiment, which can be divided into environment, hardware, and software setup. 
An overview of the environment and hardware setup will be shown in Fig.~\ref{fig:experimentalSetup}.

First, the site selected for conducting the exploration is an indoor setting, as illustrated in Fig.~\ref{fig:ExperimentMap}, which features two asymmetrical long corridors.
The total area designated for exploration measures 114.0m$^2$, with the majority of obstacles positioned in the center of the open space.
To ensure that the AGV begins from a consistent location for observation, we have positioned the WiFi router (Asus TUF Gaming AX5400) and the visualization computer at the center of the environment.
A mat is placed beneath the AGVs, as depicted in Fig.~\ref{fig:RobotSetup}, to ensure the same initial position when executing the relative transformation of the frontier and the AGV's current pose.
Furthermore, we have assessed the WiFi connectivity of the environment, noting that one end of the corridor experiences a relatively weak connection to the access point, which enables us to evaluate a partially communication-restrained environment.
An alternative configuration could involve equipping each AGV with a router and establishing a mesh network, in conjunction with the base station router, which would resolve the network issues.
However, this approach would complicate the ability to capture low connectivity scenarios in limited exploration space, and thus we will proceed without it.

Secondly, we elaborate on the particulars of AGV's sensors and hardware configuration.
Kobuki Turtlebot 2 is the AGV of choice for this experiment and is illustrated in Fig.~\ref{fig:Robot_Spec}. 
Each of the AGVs is equipped with sensors (RP LiDAR A3) and a compute unit (Intel NUC12WSHi5, Core i5-1240p, 32GB RAM, and 2TB storage).
The compute unit is installed with Ubuntu 18.04 LTS and configured with ROS Melodic~\cite{quigley2009ros}. 

Lastly, the software used in these experiments will be further described. 
To facilitate the AGV in a distributed manner, we have installed ROS MultiMaster~\cite{juan2015multi} for each of the AGVs so that the ROS system can operate on its own without depending on any other ROS Master. 
To ensure a fair comparison between the SMMR algorithm and our proposed DCTM-RRT, the AGV initilization and movebase stack (TEB-Planner~\cite{Roesmann2017Kinodynamic}) are configured to be identical. 
The main difference between these two implementations would be the different mapping configuration and exploration stacks. 
The mapping configuration for SMMR leverages modified Cartographer~\cite{Hess2016cargo} and multi-robot map merging~\cite{horner2016map}, while DCTM-RRT exploration only uses Gmapping~\cite{Abdelrasoul2016quantitative} with the position of AGVs transformed locally. 

It is important to highlight that the SMMR exploration strategy is based on a modified version of Cartographer, which requires increased computational power and may consequently operate at a slower pace or unforeseen behaviour.
As a benefit, the integrated map can be disseminated throughout the multi-robot fleet, enabling each robot to perceive the collective exploration status.
This condition is essential as failure to meet it may result in inaccurate frontier assignments, leading the AGV to frequently navigate into obstacles.

\subsection{Implementation Details and Reproducibility}
\label{subsec:reproducibility}
To facilitate reproduction of the results reported in this paper, we summarize here the concrete parameter values, module configurations, and computing environment used throughout our simulation and real-world experiments. 
The full source code, ROS launch files, and configuration files are available at \href{https://github.com/hikashi/DCTM-RRT/}{https://github.com/hikashi/DCTM-RRT/}.
Table~\ref{tbl:variable} lists the suggested values for $\alpha$ (3.0), $\beta$ (2 to 3$\times$ the laser scan range), $\psi$ (1.75, selected from the sweep in Section~\ref{subsec:parameterStudy}), and $T_{\text{rec}}$ (30s default, valid range $\{10.0,...,120.0\}$s).
In addition, the mean-shift clustering distance is fixed at 0.3~m, the stuck-detection stationary threshold $\epsilon$ at 0.10~m, the past-trajectory decay constant $c$ at 0.5, and the trajectory cache retention window at 300~s ($\leq$1500 poses per neighboring AGV).
Each AGV publishes its odometry on \textit{/shared\_position} every 0.2~s or every 0.25~m traveled, whichever occurs first. 
The distributed modules run at fixed rates, which are 50.0~Hz (local RRT frontier detector), 10.0~Hz (global RRT frontier detector), 20.0~Hz (frontier filtering module), and 5.0~Hz (goal assigner). 
The parameter setup for simulation and the real-world experiments are identical.
Simulation experiments used Ubuntu 18.04 with ROS Melodic on a workstation equipped with an Intel Core i9-10900K, 64GB RAM, and a NVIDIA RTX A6000, simulating TurtleBot3 Waffle Pi platforms in Gazebo. 
Meanwhile, real-world experiments used Kobuki TurtleBot 2 platforms, each equipped with an RPLiDAR A3 and an Intel NUC12WSHi5 (Core i5-1240P, 32GB RAM, 2TB storage) running Ubuntu 18.04 LTS with ROS Melodic and ROS MultiMaster~\cite{juan2015multi}, coordinated over an Asus TUF Gaming AX5400 WiFi router.

\subsection{Experimental Results}
\begin{figure}[h]
	\centering
	\vspace{-0.1cm}
	\includegraphics[width=0.7\textwidth]{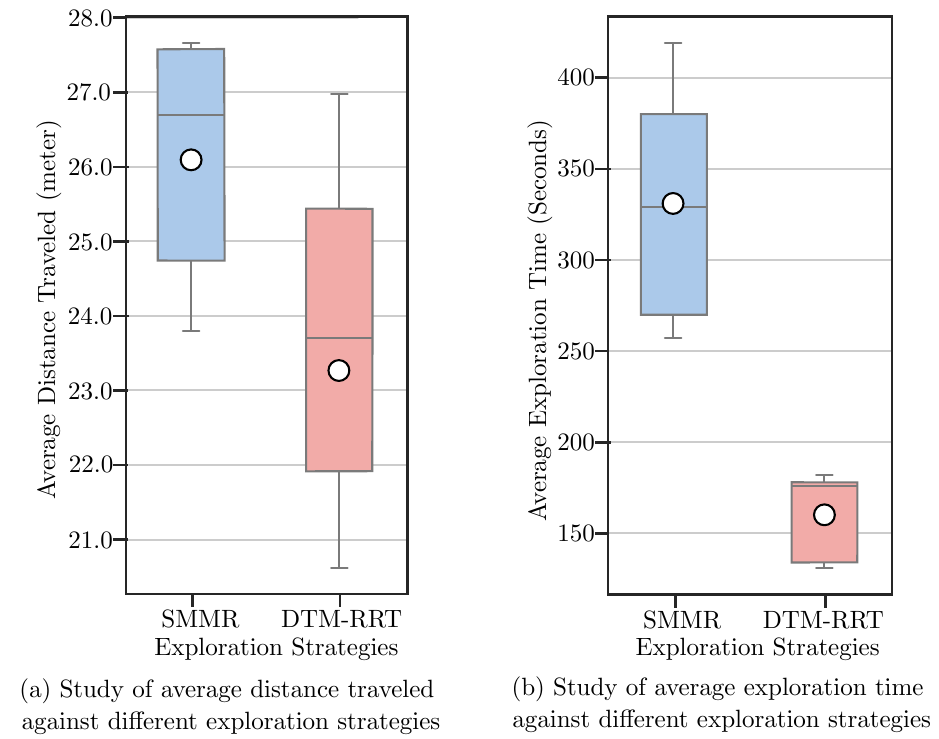} 
	\vspace{-0.1cm}
	\caption{Box plots of average distance traveled (left) and average exploration time in seconds (right) over 5 successful exploration runs comparing SMMR and the proposed DCTM-RRT in a $114.0 m^2$ indoor environment. White dot indicates the mean; center line indicates the median.}
	\label{fig:experimentResult}
	\vspace{-0.26cm}
\end{figure}

In this subsection, we have conducted the experimental testing using aforementioned setup and configuration. 
The exploration for each strategy is conducted in 5 runs, and the required metrics are recorded for further analysis. 
Similar to the simulation, if the exploration is not able to finish within 15~min (900~s with 20\% map left unexplored), we will label the exploration run as failed and replace it with a new and fresh run until there are at least five successful runs.
The results of experiment between SMMR and DCTM-RRT are shown in Fig~\ref{fig:experimentResult}.

According to the observations made from the results, DCTM-RRT demonstrates a quicker exploration time and distance covered in comparison to SMMR.
The DCTM-RRT exploration method was able to explore 206.62\% more rapidly than the SMMR method ($160.2\pm25.4$~s vs. $331.0\pm69.5$~s) regarding total exploration time, effectively making it twice as fast.
It is observed that the SMMR exploration strategies consistently engage in the exchange of submaps, which leads to congestion in the wireless network.
This results in some AGVs being unable to merge maps locally and occasionally experiencing delays in exploration.
Conversely, the DCTM-RRT exploration strategy does not rely heavily on data exchange, thus avoiding such issues.
Consequently, the congestion in network traffic caused SMMR to fail once, whereas the DCTM-RRT exploration did not face any networking problems.
It is important to highlight that the difference in average traveled distances using SMMR is minimal when compared to the DCTM-RRT exploration strategy ($23.129\pm1.879$~m vs. $26.0938\pm1.747$~m).
This discrepancy arises primarily because of SMMR places a higher priority on avoiding trajectory overlap, whereas DCTM-RRT does not treat this as a priority.

The average of each performance metric along with the success rate of exploration is presented in Table~\ref{tbl:experiment_result}.
All the DCTM-RRT explorations were completed successfully, while the SMMR had one of the simulations that was not able to be completed within 900~s and it was considered stuck.
The main reason is that AGV in SMMR was not able to update the local map, which constantly causes the goal assignment to be in the wrong position on the locally merged map.

\begin{table}[]
	\footnotesize
	\caption{Exploration results for experiment with 5 runs.}
	\centering
	\begin{tabular}{@{}c|c|c|c@{}}
		\toprule
		\begin{tabular}[c]{@{}c@{}}Exploration\\ strategies\end{tabular} & \begin{tabular}[c]{@{}c@{}}Average\\ time\end{tabular} & \begin{tabular}[c]{@{}c@{}}Average\\ distance\end{tabular}  & \multicolumn{1}{c}{\begin{tabular}[c]{@{}c@{}}Success \\ rate\end{tabular}} \\ \hline \hline
		SMMR & 331.0 & 26.09~m  & 80\% \\
		\rowcolor[HTML]{9AFF99} \begin{tabular}[c]{@{}c@{}}DCTM-RRT\\ (Proposed)\end{tabular} & \textbf{160.2} & \textbf{23.13~m}  &  \textbf{100\%} \\ \bottomrule
	\end{tabular}
	\label{tbl:experiment_result}
	\vspace{-0.5cm}
	
\end{table}

\subsection{Discussion on Computational Complexity, Scalability, and Limitations}
\label{subsec:complexity}

The computational complexity of DCTM-RRT exploration is primarily dominated by the trajectory checking and revenue weighting steps, which jointly scale as $O(n\cdot |\textbf{H}|\cdot F)$ per cycle, where $n$ is the fleet size, $|\textbf{H}|$ is the trajectory history length, and $F$ is the list of frontiers.
Additional computational cost arises from the mean-shift clustering at $O(F^2 \cdot T)$, the global and local map RRT detection at $O(k \log k)$, and the attempt-based goal assigner at $O(n\cdot F)$, though these are comparatively lightweight.
Meanwhile, the memory consumption per robot is mainly driven by the local occupancy map at $O(W\cdot \textbf{H})$ and the trajectory cache at $O(n \cdot |\textbf{H}|)$, where the 300~s retention window yields up to 1500 poses per neighboring AGV (a buffer that grows linearly with the fleet size).
It is important to highlight that the memory allocated for the storage of neighboring AGV poses can be minimized; however, we recognize that extended missions may rapidly exhaust memory resources, which requires additional validation.
As a result, the DCTM-RRT exploration stack, which was evaluated in our experimental setup (TurtleBot 2 with NUC), functions well within the constraints of CPU and memory.

From a scalability perspective, the communication overhead associated with DCTM-RRT exploration is intentionally minimized, evtwo{broadcasting merely three lightweight topics, which results in a total scaling of $O(n^2)$ for a fully connected mesh of $n$ AGVs.}
However, if future work require a large-scale implementation of involving more than 20 AGVs with reduced computational power (such as Raspberry Pi or Jetson Orin), it would be wise to modify the frequency of the existing modules (50.0~Hz for the local RRT frontier detector, 10.0~Hz for the global RRT frontier detector, 20.0~Hz for the frontier filtering module, and 5.0~Hz for the goal assigner).
Nonetheless, this adjustment may negatively impact the performance of the exploration and will necessitate further investigation.

While the benchmarking in Sections~\ref{subsec:benchmark} and~\ref{sec:deploymnet} compares DCTM-RRT as an integrated system against RRT~\cite{Umari2017Autonomous} and SMMR~\cite{Yu2021Smmr}, these comparisons do not isolate the individual contribution of each proposed component (relative pose transformation, frontier partitioning, temporal-memory-weighted cost, and stuck recovery).
Qualitatively, RRT lacks all four components and exhibits the least consistent exploration time and the lowest success rate (Table~\ref{tbl:successRate}) among all strategies tested, while SMMR incorporates a form of distributed coordination via map merging but neither frontier partitioning by relative pose nor stuck recovery, and shows intermediate performance with a single failed run (Section~\ref{sec:deploymnet}). 
This provides indirect, system-level evidence that the added components are jointly beneficial.
We have since conducted ablation of the two most readily toggleable components, the distributed goal assigner and the stuck-detection module (Section~\ref{subsec:ablation}, Table~\ref{tbl:ablation}), which indicates that both modules contribute to the overall performance.
Substituting the original assigner for the proposed assigner results in a 9.51\% increase in exploration duration and a 12.36\% increase in distance covered.	
Furthermore, deactivating the stuck detection mechanism causes the distance covered to increase by 8.37\%, and 1 out of 25 trials (4\%) does not successfully complete the exploration task.
Other module such as relative pose transformation should be independent from ablation study as it provides the common frame of reference for the distributed framework.
Eliminating this component would necessitate either map integration or an established global reference frame, which would fundamentally alter the system architecture rather than generating a simplified version of DCTM-RRT.
Conversely, the frontier partitioning mechanism and the historical trajectory cost function can be deactivated while preserving the relative pose transformation.
Evaluating these variants under the same simulation conditions is left for future work.

The results documented in Sections~\ref{subsec:parameterStudy}--\ref{sec:deploymnet} are reported as mean $\pm$ standard deviation derived from multiple runs (25 runs per configuration in simulation, 5 runs per strategy in real-world testing), with Figures~\ref{fig:Sim1_result} and \ref{fig:Sim2_result} offering supplementary representation of the full distribution via violin and box plots. 
For the benchmark in Section~\ref{subsec:benchmark}, we have conducted statistical hypothesis testing (Welch's $t$-test and Mann--Whitney $U$ test with Holm--Bonferroni correction) and computed effect sizes (Hedges' $g$) using individual per-run data.
This analysis has demonstrated that the majority of the documented improvements exhibit statistical significance, thereby distinguishing them from mere run-to-run variability.
Nevertheless, the remaining results, such as the parameter study, the ablation study, and the real-world experiments with only 5 runs per strategy, have not yet undergone comparable statistical evaluation, and we intend to incorporate these statistical methodologies in a comprehensive revision of this research.

Beyond computational and scalability considerations, we identify three additional constraints that define the scope within which our findings should be applied. 
First, concerning communication reliability, our practical evaluation (Section~\ref{sec:deploymnet}) tested a partially compromised WiFi connection at one corridor location rather than sustained, complete communication failure throughout the mission.
Although the fault-tolerance design enables each AGV to rely on its most recent known state (Section~\ref{subsec:systemarchitect}), we have not separately measured exploration effectiveness when an AGV experiences total and persistent disconnection. 
Second, concerning rapidly changing environments, the frontier identification and refinement processes depend on each AGV's local occupancy representation, which lacks the capability to differentiate temporary dynamic obstacles (such as pedestrians or moving vehicles) from permanent structures. 
This could lead to frontier misclassification or repeated detection in such conditions, and specialized management of dynamic obstacles, as recently demonstrated by~\cite{chu2025multi} using a dual-layer auction-and-Q-learning strategy, remains outside the current implementation. 
Third, concerning large-scale robot teams, our testing encompassed fleets with up to 5 AGVs in both simulated and real-world setting.
While the $O(n^2)$ communication overhead and $O(n\cdot|\textbf{H}|\cdot F)$ per-iteration processing complexity identified above suggest where performance limitations would manifest, we have not experimentally demonstrated DCTM-RRT performance with the large scle AGV deployments (i.e. 20 AGVs) anticipated for extensive real-world applications. 
These constraints do not diminish the enhancements documented in Sections~\ref{sec:simulation} and~\ref{sec:deploymnet}, which were established under the specified test parameters, but they establish the limits of demonstrated effectiveness and indicate promising directions for subsequent investigation outlined in Section~\ref{sec:conclusion}.

\section{Conclusion and Future Works}
\label{sec:conclusion}

In this paper, we introduce DCTM-RRT, a distributed and communication-efficient temporal-memory-based RRT exploration strategy designed for multi-AGV fleets operating in unknown environments. 
The primary contribution is a fully distributed framework that eliminates the requirement for map sharing among AGVs by leveraging relative pose transformation. 
This enables each AGV to independently interpret the positions, objectives, and detected frontiers of neighboring AGVs directly within its own local coordinate system, without depending on a centralized TF tree or an integrated global map. 
Complementing this approach, a Voronoi-inspired frontier allocation scheme, a temporal-memory-weighted objective function that minimizes revisiting of neighboring AGVs' recent paths, and a mechanism for handling stuck situations collectively enable each AGV to conduct autonomous exploration while maintaining coordination with the broader fleet under limited communication bandwidth.

These contributions result in measurable, consistent enhancements compared to existing exploration methodologies. 
In simulation, DCTM-RRT decreased exploration duration by 137.19\% to 209.61\% relative to RRT and SMMR baselines across fleet configurations of 2 to 5 AGVs, while maintaining a 100\% success rate across all tested scenarios. 
By contrast, RRT exploration achieved 52\% and SMMR achieved 88\% success rates at 5 AGVs, as presented in Table~\ref{tbl:successRate}.
Compared with the recent distributed MEF-Explore~\cite{pongsirijinda2025mef}, DCTM-RRT with Gmapping achieved a shorter exploration time and a shorter traveled distance for all fleet sizes, with MEF-Explore requiring 11.95\% to 27.12\% more exploration time.
MEF-Explore achieved an 88\% success rate at 5 AGVs, with failures caused by goals assigned inside obstacles and congestion among AGVs, whereas DCTM-RRT + Gmapping completed all runs in the tested scenarios.
Its data transmission overhead, averaging 151.67$\pm$13.96~KB per AGV, remains 19.12$\times$ to 24.93$\times$ lower than RRT and SMMR respectively, primarily because it transmits only lightweight pose, goal, and frontier-point information rather than complete submaps (Table~\ref{tbl:dataTransmission}). 
These simulation findings were validated through practical implementation on Kobuki TurtleBot 2 platforms, where DCTM-RRT completed exploration 206.62\% faster than SMMR (160.2$\pm$25.4~s vs. 331.0$\pm$69.5~s) with a 100\% success rate compared to SMMR's 80\%, within a partially bandwidth-limited 114.0m$^2$ indoor setting (Section~\ref{sec:deploymnet}). 
Collectively, these outcomes demonstrate that a fully decentralized, map-sharing-free design proves not merely feasible but, in our evaluations, superior in speed and dependability relative to approaches dependent on centralized or integrated maps. 
This represents a critical insight for deploying AGV systems in settings where consistent, high-capacity communication infrastructure cannot be assured.

These findings are subject to important limitations that define their applicability.
First, DCTM-RRT presumes that each AGV possesses knowledge of its own and neighboring AGVs' initial positions upon initialization and employs local SLAM rather than globally corrected SLAM.
During extended missions, this approach can accumulate positional drift without an integrated correction mechanism. 
Second, as discussed in Section~\ref{subsec:complexity}, our empirical evaluation employed a partially compromised communication link instead of complete or sustained communication failure, and excluded highly dynamic obstacles and fleets exceeding 5 AGVs.
Consequently, DCTM-RRT's performance under full AGV disconnection in dynamic settings, or at larger scales ($>$20 AGVs) requires further empirical validation. 
Third, apart from the benchmark in Section~\ref{subsec:benchmark}, the documented improvements are presented as mean $\pm$ standard deviation without formal statistical significance testing.
In addition, although the goal-assigner and stuck-detection modules have subsequently undergone isolated evaluation through a dedicated ablation study (Section~\ref{subsec:ablation}), the individual contributions of the relative pose transformation and frontier partitioning components, which form the foundation of the distributed architecture, remain unquantified.
We regard these as clear opportunities for future investigation rather than fundamental deficiencies in the proposed architecture, and we address them in detail below.

Building on these limitations, our future work is organized around three priorities. 
\begin{itemize}
	\item \textit{Robustness under harsher communication and environmental conditions}: The enhancement of the fault-tolerance mechanism encompasses the capability to address intentional, prolonged communication interruptions originating from individual AGVs, encompassing controlled-failure assessments (such as deliberately terminating communication from a single AGV during an active mission) and the assessment of DCTM-RRT performance in substantially dynamic operational contexts (including mobile obstacles or personnel, environments filled with smoke, structurally compromised buildings, or expansive outdoor regions). 
	Furthermore, the deployment of larger fleet configurations (i.e. exceeding 20 AGVs) on computationally restricted hardware platforms such as Raspberry Pi or Jetson Orin necessitates the recalibration of the module frequencies examined in Section~\ref{subsec:complexity}.
	
	\item \textit{Deeper empirical validation}: The ablation study in Section~\ref{subsec:ablation} can be extended with three additional configurations under the same simulation conditions.
	(1) DCTM-RRT without frontier partitioning, where each AGV considers all frontiers and coordination relies only on the goal history check.
	(2) DCTM-RRT without the past trajectory cost, where the past trajectory weight is removed from the revenue function.
	(3) DCTM-RRT with the relative pose transformation replaced by a shared global frame, such as one obtained from map merging.
	The third configuration changes the communication architecture, so it would quantify the effect of the coordination frame rather than that of a single module.
	Additionally, a comprehensive sensitivity analysis examining the joint effects of $\alpha$, $\beta$, and $T_{\text{rec}}$ should be conducted, accompanied by the formal statistical significance testing procedures outlined in Section~\ref{subsec:complexity}.
	Since these parameters interact with each other, this analysis can be formulated as a joint parameter optimization problem across different fleet sizes and environments.
	Furthermore, beyond MEF-Explore~\cite{pongsirijinda2025mef}, which has been benchmarked in Section~\ref{subsec:benchmark}, a rigorous, equitable comparative evaluation should be performed against the other contemporary distributed exploration methodologies referenced in~\cite{wen2025rapid,Zhou2023RACER,ning2024hms} and  Table~\ref{tbl:sotaComparison}.
	Such a comparison would require harmonizing the ROS implementations, simulation frameworks, and algorithmic implementations across a unified, standardized computational infrastructure to ensure methodological fairness and validity. 
	The process of reproducing and validating each baseline method represents a considerable research effort. 
	Extending this undertaking to encompass all recent methodologies within the current revision timeline would necessitate compromising either verification rigor or comparative equity.

	\item \textit{Robustness to localization uncertainty}: Incorporating a distributed localization module capable of managing compromised odometry and communication limitations would address the previously identified drift problem. 
	Additionally, integrating an advanced path planning algorithm into the stuck-recovery module could further improve the exploration progress currently beyond current study's scope.
	Collectively, these enhancements would transition DCTM-RRT from an established proof of concept to a comprehensively validated methodology suited for the complete spectrum of operational scenarios that deployed AGV fleets encounter in practice, while maintaining compatibility with diverse sensor configurations and ensuring sustained robustness.
	
\end{itemize}

Collectively, these results demonstrate that fully distributed coordination without map sharing constitutes a feasible and pragmatic foundation for multi-AGV exploration, rather than representing an unavoidable compromise necessitated by communication bandwidth limitations. We anticipate that the priorities outlined herein will serve to reduce the gap between standardized laboratory experimentation and the diverse communication dynamics and environmental complexities experienced during real-world field deployment.

\bibliographystyle{apalike}
\bibliography{jfrExampleRefs}

\end{document}